\documentclass{article}
\usepackage{agyeya}						

\usepackage{booktabs}						
\usepackage{multirow}						
\usepackage{amsfonts}						
\usepackage{graphicx}						

\usepackage{adjustbox}

\usepackage[numbers,compress,sort]{natbib}	

\title{Probe-Guided Reinforcement Learning for Vision-Language Models}

\author[Reddy et al.]{%
Sathwik Reddy$^{1,2,\dagger}$\qquad
Arihant Rastogi$^{1}$\qquad
Hari Aakash K$^{1}$\qquad
Khai-Nguyen Nguyen$^{3}$\\[0.2em]
Ponnurangam Kumaraguru$^{1}$\qquad
Chirag Agarwal$^{2,3}$}
\affiliation{%
$^{1}$IIIT Hyderabad\qquad
$^{2}$Agyeya Research\qquad
$^{3}$University of Virginia\\[0.6em]
{\normalsize\href{https://vishnusathwikreddy.github.io/SPIRO/}{Project page}\quad$\cdot$\quad
\href{https://github.com/vishnusathwikreddy/SPIRO}{Code}\quad$\cdot$\quad
\href{https://huggingface.co/collections/sathwikreddy0400/spiro-6b1719fd1aeab07e4ac87126}{Models}}}
\makeatletter
\gdef\@correspondence{\textbf{Correspondence:}\quad
\href{mailto:chintala.reddy@research.iiit.ac.in}{Sathwik Reddy}, 
\href{mailto:chiragagarwal@agyeya.com}{Chirag Agarwal}}
\makeatother

\newcommand{\xhdr}[1]{\vspace{0em}\noindent{{\bf #1.}}}

\newcommand{\eg}{\textit{e.g.}\xspace}
\newcommand{\method}{\textsc{Spiro}\xspace}

\newcommand{\hide}[1]{}

\usepackage{colortbl}

\definecolor{Gray}{gray}{0.9}
\definecolor{LightCyan}{rgb}{0.88,1,1}
\definecolor{darkred}{rgb}{0.8,0.1,0.1}
\definecolor{darkyellow}{rgb}{0.95, 0.68, 0.22}
\definecolor{darkgreen}{rgb}{0.1,0.8,0.1}
\newcolumntype{a}{>{\columncolor{Gray}}c}
\newcolumntype{b}{>{\columncolor{white}}c}

\AtEndPreamble{%
  \usepackage[capitalize]{cleveref}%
  \crefname{section}{Sec.}{Secs.}\Crefname{section}{Section}{Sections}%
  \crefname{table}{Tab.}{Tabs.}\Crefname{table}{Table}{Tables}%
  \crefname{figure}{Fig.}{Figs.}\Crefname{figure}{Figure}{Figures}%
  \crefname{appendix}{App.}{Apps.}\Crefname{appendix}{Appendix}{Appendices}%
}

\begin{document}

\maketitle
\begin{abstract}
    \looseness=-1 Vision-language models (VLMs) frequently hallucinate, generating objects, attributes, and relations that are not grounded in the input image. Although reinforcement learning (RL) has emerged as a promising mitigation strategy, existing methods rely on costly external reward signals, such as LLM judges, object detectors, or human annotations, that typically only score responses globally. In this work, we introduce \method (Self-Probe Internal Reward Optimisation), a novel framework that trains lightweight probes on a frozen model's activations and uses them as token-span rewards for RL fine-tuning via Group Relative Policy Optimization (GRPO). On average across five VLMs from three model families, we show that \method is highly effective and generalizable, where it reduces hallucinations by 37.14\% on MSCOCO. Furthermore, it demonstrates strong cross-dataset generalization, achieving an average hallucination reduction of 32.23\% on out-of-distribution images from DOCCI. We also show that probes trained on MSCOCO transfer seamlessly as reward models when RL fine-tuning on DOCCI and Open Images, yielding a 42.59\% and 41.14\% reduction in hallucinations respectively. Notably, \method achieves these results using only 1,200 images and 300 training steps, offering a highly data and compute-efficient framework that outperforms existing mitigation techniques. Beyond image captioning, \method extends to visual question-answering tasks, significantly improving the reliability of object existence predictions and multimodal reasoning. To our knowledge, \method is the first framework to repurpose interpretability probes as intrinsic RL rewards, establishing a highly efficient new paradigm for grounding large vision-language models.     
\end{abstract}

\section{Introduction}
\label{sec:intro}
\begin{figure}[t]
\centering
\includegraphics[width=\linewidth]{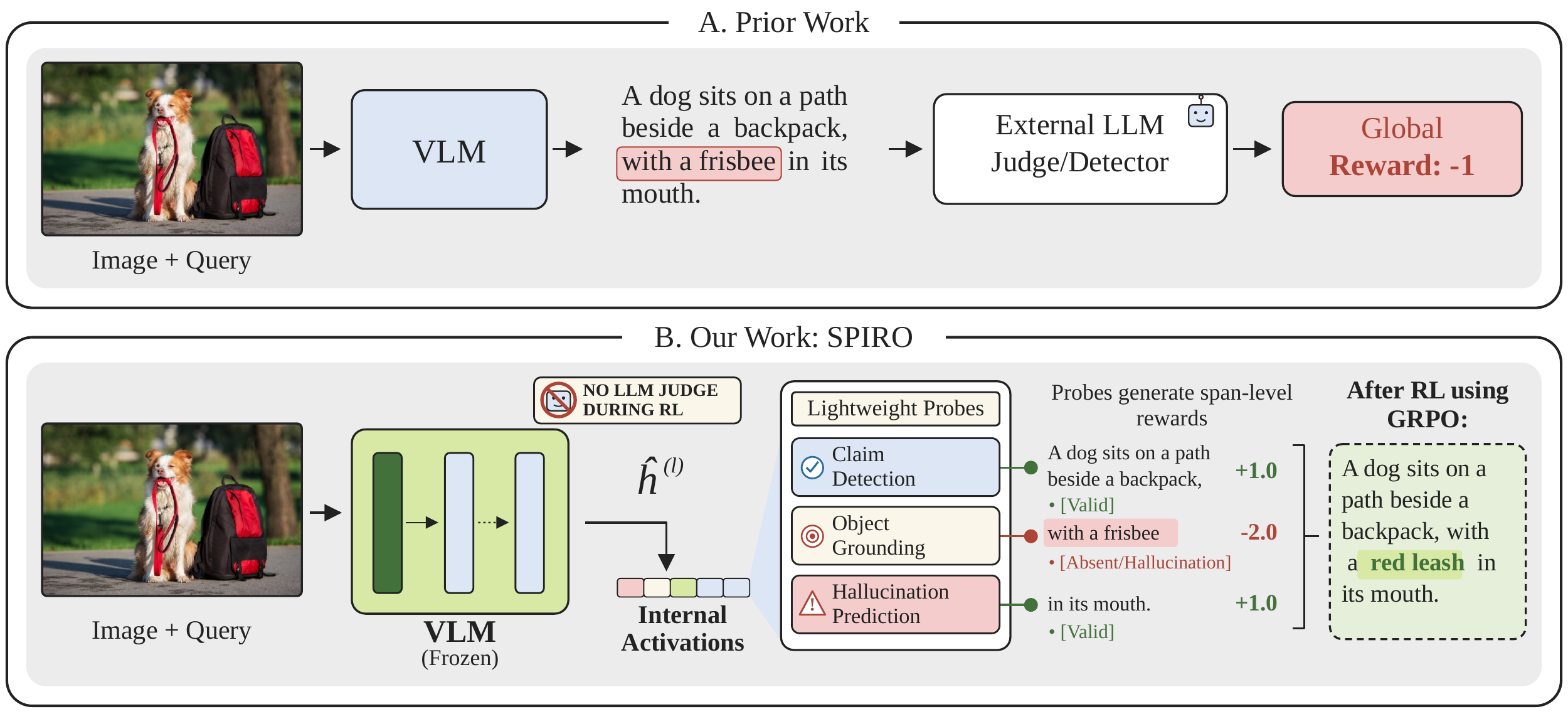}
\caption{\looseness=-1 Comparison of RL paradigms for mitigating hallucinations in VLMs. \textbf{(A)} Existing approaches rely on expensive external LLM judge/detectors to evaluate generated captions and assign a coarse, global reward for the entire generated response. \textbf{(B)} \method utilizes lightweight probes on the frozen VLM's internal activations, providing cheap, span-level rewards that precisely penalize hallucinated segments (\eg, ``-2.0'' for ``\textit{with a frisbee}'') while rewarding valid spans. Using these signals for GRPO, \method efficiently isolates exact hallucinations to learn fully grounded policies.
}
\captionsetup{hypcap=true}
\label{fig:intro_figure}%
\end{figure}
While large vision-language models (VLMs) excel at producing fluent and detailed image descriptions, they frequently suffer from hallucinations (\eg, fabricating objects, attributes, and relations) that lack any grounding in the visual input~\cite{rohrbach2018object,li2023evaluating,bai2025hallucinationmultimodallargelanguage} (see \cref{fig:intro_figure}). Additionally, VLMs typically assert these hallucinations with the same high confidence as factual content. This overconfidence obfuscates errors for both developers and end-users, restricting the reliable deployment of VLMs in applications where strict visual grounding is critical.

\looseness=-1 Existing mitigation strategies broadly fall into two paradigms: decoding-time interventions that modify logits or attention patterns at inference~\cite{leng2024mitigating,liu2024paying,sarkar2025spin,qin2026we}, and training-time methods leveraging preference optimization or reinforcement learning~\cite{he-etal-2025-evaluating,xiao2025detecting,compagnoni2025mitigating,peng2025mitigating,hou2026ves,liu2026anchorfinal}. While decoding methods offer lightweight steering, training-time approaches require explicit supervisory signals to penalize hallucinations. Currently, these signals rely heavily on external mechanisms, such as rule-based evaluations against ground-truth annotations, off-the-shelf object detectors, or expensive LLM judges. We argue that relying on external reward signals is inherently flawed as they are computationally \emph{costly}, exhibit poor out-of-distribution generalization, and remain fundamentally \emph{coarse}. By assigning a global scalar reward to an entire response, these methods ignore the reality that a hallucination is typically a localized error embedded within an otherwise accurate caption. 

\looseness=-1 Recent advances in the field of mechanistic interpretability demonstrate the utility of \textit{probing} internal representations, revealing that an LLM's hidden states linearly encode the correctness of its own outputs, effectively signaling when the model is hallucinating~\cite{azaria2023internal,marks2023geometry,orgad2025llms}. Recent works have shown a similar pattern in VLMs, where projecting their image representations onto the vocabulary assigns higher confidence to visually-grounded objects than to hallucinated ones~\cite{jiang2025interpreting}, and steering their latent features at inference reduces hallucinations~\cite{liu2025reducing}. These findings motivate a fundamental question: \textit{\textbf{if a VLM intrinsically registers its own hallucinations, can we eliminate the reliance on costly external judges entirely?}}

\begin{figure*}[t]
    \centering
    \includegraphics[width=\textwidth]{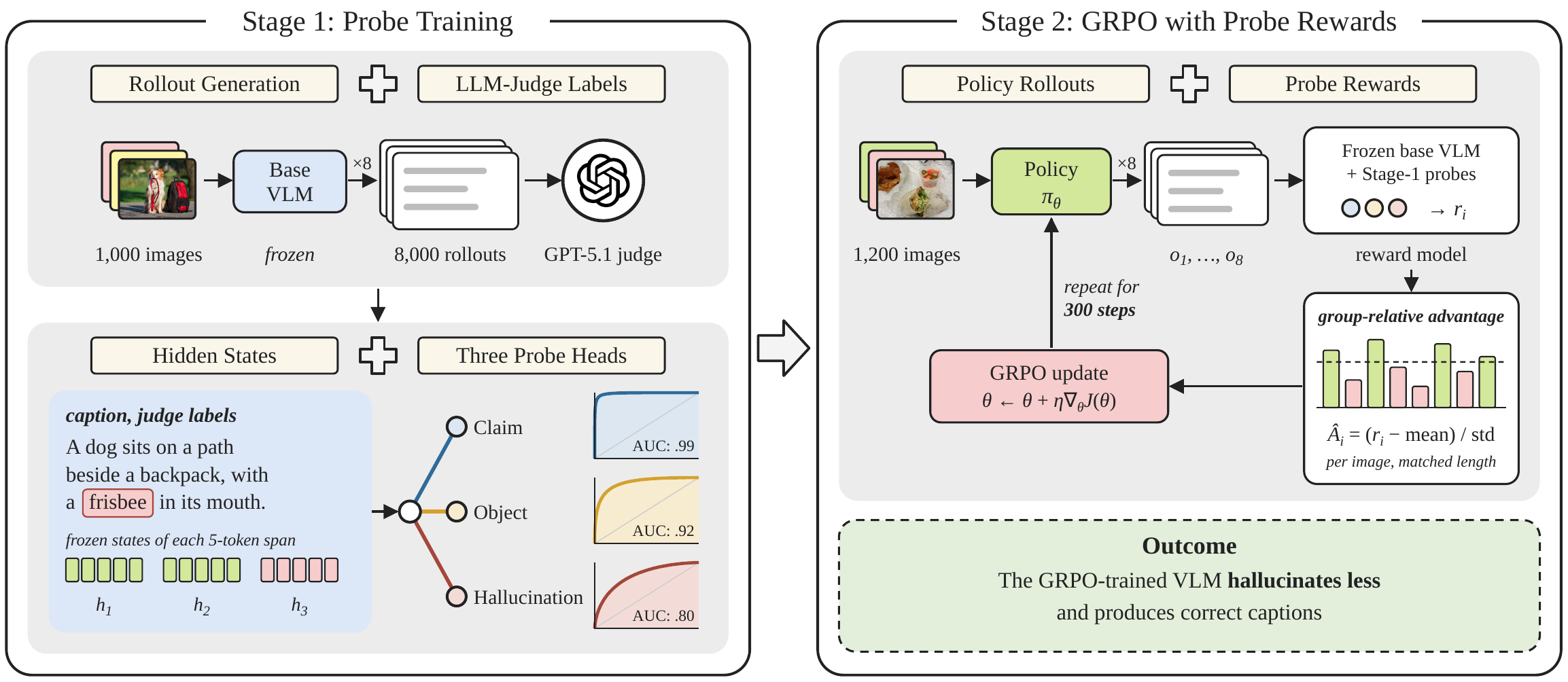}
    \caption{\looseness=-1\textbf{Overview of \method{}.} \textbf{Stage 1 (Probe Training):} The frozen base VLM samples eight captions for each of 1,000 images (8,000 rollouts), and a GPT-5.1 judge marks hallucinated spans, \eg, a \textit{``frisbee''} in place of the dog's leash. On the frozen hidden states of each five-token group, we train three probe heads: \textcolor[HTML]{2E6B9A}{\textit{claim}}, \textcolor[HTML]{D4A12F}{\textit{object}}, and \textcolor[HTML]{A5463A}{\textit{hallucination}}. \textbf{Stage 2 (GRPO with Probe Rewards):} For each of 1,200 images (disjoint from Stage 1), the policy $\pi_\theta$ samples eight rollouts $o_1,\dots,o_8$. A frozen copy of the base VLM with the Stage~1 probes scores each rollout, the rewards are converted into group-relative advantages within each image at matched caption length, and the policy is updated for 300 GRPO steps. The final checkpoints are evaluated on images from COCO, DOCCI and Open Images.}
    \label{fig:method}
\end{figure*}

While recent work such as RLFR~\cite{prasad2026featuresrewardsscalablesupervision} has taken initial steps in this direction for text-only models, by training probes on a frozen LLM to flag likely hallucinated entities in long-form answers, it rewards the policy's interventions that retract or correct them, with LLM judges checking each intervention. We investigate whether lightweight probes on a VLM's hidden states can serve as cheap, span-level rewards to directly optimize visual grounding. We propose \method, a GRPO-based ~\cite{shao2024deepseekmathpushinglimitsmathematical} framework that derives its reward signal directly from \textit{probes} trained on the frozen base model's own activations (see \cref{fig:method}). The \method framework operates in two distinct stages. In the first offline stage, the base model captions a small subset of COCO~\cite{lin2014microsoft} images, and a vision-language judge annotates the hallucinated spans. We then train three lightweight probe heads on the frozen hidden states of each five-token span: (1) a \emph{hallucination} head to predict the judge's labels, (2) a \emph{claim} head to detect when a new object is introduced, and (3) an \emph{object} head, supervised by COCO annotations, to predict whether that object is absent from the image. In the second stage, a frozen copy of the base model equipped with these probes evaluates each generated rollout. Our proposed reward mechanism is highly localized, where introducing a new object yields a positive reward \textit{only} if the object is likely present, but incurs a penalty if it is likely absent, with additional penalties applied to spans predicted as hallucinations. Finally, to account for the fact that shorter captions inherently present fewer opportunities for hallucination ~\cite{singhal2023long,park2024disentangling}, each rollout is compared exclusively against other rollouts for the same image that have been truncated to an identical length. Crucially, because no external judge, detector, or annotation is queried during the RL phase, the policy can be efficiently trained on completely unlabeled images in DOCCI~\cite{onoe2024docci} and Open Images~\cite{kuznetsova2020open}. 

\looseness=-1\noindent \xhdr{Contributions} Our key contributions are: 1) We propose \textbf{\method}, a GRPO framework that replaces external judges, detectors and annotations during RL with with a reward built from span-level scores of lightweight probes on the frozen model's hidden states. 2) Across five VLMs from three families, \method reduces judged hallucinations by 37.14\% on MSCOCO using only 1,200 images and 300 RL steps, with as many or fewer errors and higher object recall than detector-based methods. 3) Our MSCOCO-trained probes transfer. \method reduces hallucinations by 32.23\% on out-of-distribution DOCCI images, and the same probes reward RL directly on DOCCI (42.59\%) and Open Images (41.14\%).

\section{Related Work}
\label{sec:related}

Our work lies at the intersection of interpretable probes, visual grounding and hallucination in VLMs, and reward objectives, which we describe below.

\looseness=-1\noindent\textbf{Hallucination mitigation in VLMs.}
Object hallucination was first measured in captions with CHAIR \cite{rohrbach2018object}, and later
as object-existence questions and broader visual reasoning failures
\cite{bai2025hallucinationmultimodallargelanguage, li2023evaluating,guan2024hallusionbench,wang2024haloquest}.
Decoding-time methods reduce it without training by contrasting outputs against a distorted image or internal counterfactual or by reweighting attention to image tokens
\cite{leng2024mitigating,liu2024paying,sarkar2025spin,qin2026we}, but add inference cost. Training-time methods update the model, most often with DPO
\cite{rafailov2023direct}, with preference pairs built from object annotations, object detectors or automatic
hallucination scores \cite{he-etal-2025-evaluating,compagnoni2025mitigating,xiao2025detecting,peng2025mitigating}. The
signal that marks a hallucination therefore comes from outside the model but \method takes it from the model's own hidden states. 

\looseness=-1\noindent\textbf{Rewards for multimodal RL.}
Reinforcement learning reduces hallucination by optimizing responses against a reward, from
factually augmented RLHF \cite{sun2024aligning} to recent GRPO methods that reward reliance on
visual evidence \cite{hou2026ves,liu2026anchorfinal}. These rewards either query an external
verifier, such as an annotation-based CHAIR check, or score the response as a whole. Fine-grained
reward models score individual sentences or tokens \cite{jing2025fgaifaligninglargevisionlanguage,fu2025tldr}, but are separate
models that must be trained and run alongside the policy. Rewards can also be
gamed through length with preference-based rewards favoring longer responses
\cite{singhal2023long,park2024disentangling,dubois2025lengthcontrolledalpacaevalsimpleway}, and GRPO's normalization interacts
with response length \cite{liu2025understandingr1zeroliketrainingcritical}. For hallucination the bias runs the other way, since a
shorter caption has fewer chances to be wrong. The reward of \method is span-level, queries no
judge, detector or annotation during RL, and compares the rollouts of an image at equal length.

\looseness=-1\noindent\textbf{Probes on internal representations.}
Probes on hidden states can recover whether a LLM's statement is true or whether it is
about to hallucinate \cite{burns2024discoveringlatentknowledgelanguage,azaria2023internal,marks2023geometry,orgad2025llms}, and
similar signals exist in VLMs \cite{jiang2025interpreting}. Such probes have been used for detection,
for steering at inference time \cite{liu2025reducing} and for reranking sampled completions
\cite{li2024qprobelightweightapproachreward}. Closest to our work,
RLFR \cite{prasad2026featuresrewardsscalablesupervision} addresses long-form hallucinations by incorporating internal state probing directly into the alignment pipeline. Their framework identifies hallucination-prone tokens via a trained probe on the base LLM, and optimizes a generation policy to actively correct these errors using feedback from an auxiliary LLM evaluator. \method instead rewards the caption itself: the reward
is a closed-form function of probe outputs on every five-token span, so a single unsupported object
lowers the reward without penalizing the rest of the caption, and no generative judge is queried
during RL.

\section{Our Framework: \method}
\label{sec:method}
\Cref{fig:method} provides an overview of our framework. First, we train three span-level probes on the hidden states of the frozen base model (\cref{sec:probe}). Next, we combine their outputs into a reward that scores
every five-token span, raising it for object mentions that are likely present and lowering it for spans that are likely hallucinated, and sum these scores into one reward per caption (\cref{sec:reward}). Finally, we optimize the policy using GRPO, evaluating each sampled caption exclusively against peer rollouts for the same image that have been matched by length (\cref{sec:rl}).

\subsection{Span-level probes}
\label{sec:probe}

\noindent\textbf{Labels.} For a subset of 1{,}000 COCO images, we sample $N=8$ captions per image from the base policy $\pi_0$ using the prompt ``\textit{Describe this image in detail.}'' A frontier vision-language judge (GPT-5.1) evaluates each image-caption pair to extract  any text span explicitly contradicted by the visual context, categorizing the hallucination by type (object, attribute, or relation). To ensure high-precision feedback, the judge is instructed to ignore unverifiable details and tolerate hedged claims, penalizing them only if the referenced object is unambiguously absent (\cref{sec:supp_impl}). Additionally, we utilize ground-truth COCO annotations to derive a secondary label indicating whether explicitly named objects are present in the image. Both sets of labels are generated strictly offline prior to the RL phase.

\looseness=-1\noindent\textbf{Features.} Rather than labeling an entire caption as hallucinated or clean, \method evaluates captions at a finer granularity. To decouple the probe's evaluation granularity from the arbitrary boundaries of the judge's annotations, we partition each caption into fixed, non-overlapping spans, which are contiguous segments of $k=5$ tokens. We then process the caption through the frozen base model using teacher forcing. Each token span $s$ is represented by the mean hidden state $h_s$ of its constituent tokens, extracted from layer $\ell=\lfloor 3L/4 \rfloor$ of the $L$-layer language model.


\looseness=-1\noindent\textbf{Multi-head Probes.} Each head is a small MLP on $h_s$, trained with a
binary cross-entropy loss and calibrated with Platt scaling, so that its output can be compared with a
fixed threshold in the reward (\cref{sec:supp_impl}).
\textbf{(1)} The \emph{claim probe} $p_{\text{c}}(s)$ predicts whether $s$ names one of the 80 COCO
categories for the first time in the caption. Only these first mentions count in the object term of
the reward, so text that names no new object does not affect it, and repeating an already-named object
adds nothing, which keeps the model from making repeated claims.
\textbf{(2)} The \emph{object probe} $p_{\text{o}}(s)$ is trained only on these first mentions and predicts
the probability that the named object is \emph{absent} from the image, according to the COCO
annotations. It decides whether each first mention raises or lowers the reward: an object that is
likely present raises it and one that is likely absent lowers it, so the model is rewarded for naming
the objects that are there, not only for avoiding those that are not.
\textbf{(3)} The \emph{hallucination probe} $p_{\text{h}}(s)$ predicts whether $s$ overlaps with a sequence of tokens the judge has flagged as a hallucination of any type. It covers what the other two probes cannot see: wrong attributes, counts
and relations, and objects outside the COCO categories. Every span it marks as likely wrong lowers the
reward, wherever it appears in the caption.

\looseness=-1\noindent\textbf{Why a separate object probe?} Although the judge's labels include object-level errors, the general hallucination probe struggles to accurately score object mentions. Because the majority of flagged spans correspond to \textbf{incorrect attributes, relations, or complex clauses}, the hallucination probe receives insufficient supervisory signal regarding explicit object presence. Consequently, when evaluating spans that introduce a new object in Qwen2.5-VL-3B captions, it separates absent from present objects with an AUROC of just $0.66$. This underperforms a simple positional baseline ($0.72$ AUROC) that exploits the prior that objects introduced later in a caption are more likely to be hallucinated. To address this, our dedicated object probe utilizes the same hidden states but is explicitly supervised using COCO object presence annotations. This targeted training yields a significantly higher AUROC of $0.93$ (see ~\cref{sec:supp_transfer} for more details). Importantly, the object probe does not merely exploit heuristic shortcuts, such as risky categories or late token positions. When evaluated strictly within a single frequent category or position range, it maintains a strong AUROC of $[0.82, 0.97]$. Crucially, ground-truth annotations are confined to this offline training phase; during RL, the probe effortlessly evaluates captions for completely unannotated images. Next, we detail how this improved precision translates into a more effective reward signal.

\subsection{Reward}
\label{sec:reward}

$S(y)$ is the set of the spans in a caption. The reward of a caption $y$ with spans $S(y)$ is:
\begin{equation}
    \begin{split}
        R(y) = {} & \sum_{s\in S(y)} \max\!\big(0,\, p_{\text{c}}(s) - \tau\big)\big(\theta - p_{\text{o}}(s)\big) \\
                  & - \lambda \sum_{s\in S(y)} \max\!\big(0,\, p_{\text{h}}(s) - \tau_{\text{r}}\big).
    \end{split}
    \label{eq:reward}
\end{equation}

\noindent\textbf{Object term.} The first term exclusively evaluates token spans that introduce a new object. Specifically, a span's weight is set to zero if its claim probability falls below a threshold $\tau$, and scales monotonically for values above $\tau$. Consequently, spans that introduce no object do not affect this term. A named object adds to the reward when its probability of being absent is below $\theta$ and subtracts from it when above. The term therefore rewards naming objects that are present, not just avoiding objects that are absent: a caption that drops a likely-present object loses that object's contribution, so the policy cannot raise its reward by naming fewer objects, and because the claim probe fires only on first mentions, it cannot raise it by repeating one. Scored with the object probe, this term prefers the caption with fewer wrong objects in 69\% of same-image pairs of equal length; scored with the hallucination probe in place of $p_{\text{o}}$, in only 46\%, below chance (\cref{sec:supp_selection_diag}).

\noindent\textbf{Hallucination term.}
The second term lowers the reward for every span that the hallucination probe considers likely to
be wrong. It covers the errors outside the object vocabulary, such as wrong attributes, counts and
relations. On its own it would favor captions that say little; the length-matched comparison of
\cref{sec:rl} removes this incentive.

\noindent\textbf{Choosing the parameters.}
The four parameters are set per model before RL, from base-model captions of held-out probe-test
images. Comparing same-image captions cut to equal length, a setting must
(i) prefer the caption with fewer wrong COCO objects in more than 60\% of pairs, (ii) among captions
with equally many wrong objects, prefer the one that names more annotated objects in at least 65\%,
and (iii) not rise when a caption is replaced with filler text, rise when the judge-flagged spans
are removed and fall when the other spans are removed. Among the settings of a small grid that pass
all three checks, we take the one that scores best on (i).
For Qwen2.5-VL-3B, this yields $\tau=\tau_{\text{r}}=0.35$,
$\theta=0.3$ and $\lambda=0.1$, which we reuse for Qwen2.5-VL-7B. We apply the same procedure to set the parameters separately for LLaVA-1.5-7B, LLaVA-1.5-13B and Gemma~4 12B.
(Details in {\cref{sec:supp_transfer,sec:supp_selection}})

\subsection{Length-matched GRPO}
\label{sec:rl}


\noindent\textbf{Comparing captions at equal length.}
GRPO samples $N$ captions $y_1,\dots,y_N$ for each image and uses their
rewards, normalized across the image's samples, as advantages. Because $R$ in \cref{eq:reward} sums
over spans and its hallucination term only subtracts, a caption that stops earlier collects fewer
penalties, so raw rewards favor captions that stop early, whatever their rate of errors. Dividing $R$
by length would not fix this: the object term would no longer reward naming more present objects,
and adding generic text would lower the average penalty. We therefore compare each caption only with
the other captions of its image cut to the same length. Let $n_j$ be the number of spans of $y_j$ and
$y_j[{:}m]$ its first $m$ spans. The reward caption $j$ receives is:
\begin{equation}
    r_j = R\big(y_j[{:}m_j]\big) - \frac{1}{|C_j|}\sum_{i\in C_j} R\big(y_i[{:}m_j]\big),
    \label{eq:matched}
\end{equation}
where $m_j = \min\big(n_j, \max_{i\neq j} n_i\big)$ and $C_j = \{i \neq j : n_i \geq m_j\}$, so a
caption longer than all others of its image is compared at the next longest length. The matched
rewards $r_j$ replace $R(y_j)$ in GRPO's per-image normalization. Stopping early or running long
does not change $r_j$ by itself; only what a caption says up to a given length does. The evaluation
uses the same comparison (\cref{sec:experiments}).

\looseness=-1\noindent\textbf{Training.} To compute the reward, each generated caption is teacher-forced through a \emph{frozen} copy of the VLM. This forward pass is strategically truncated at layer $\ell$ to ensure the probes always process the exact representation space they were trained on, insulating them from subsequent policy drift. During the RL phase, we fine-tune the language model using LoRA adapters~\cite{hu2021loralowrankadaptationlarge} for 300 steps using just 1,200 unique images (\cref{sec:supp_impl}). Crucially, because the reward formulation is entirely self-contained (costing only a single partial forward pass of the frozen VLM), we eliminate all dependencies on external annotations, LLM judges, object detectors, length penalties, or formatting heuristics during RL. Consequently, the policy can be efficiently optimized on completely unlabeled image datasets.

\section{Experimental Setup}
\label{sec:experiments}

\begin{table*}[h]
    \centering
    \scriptsize
    \caption{\looseness=-1\textbf{Hallucination results on the COCO RL-test split.} \emph{Full length} evaluates captions as generated. A judge labels each error in a caption as an object, attribute, relation, or count error. \emph{Judged err./cap.}: all judged errors per caption. \emph{Object}: object errors per caption. \emph{Attr.+rel.+count}: attribute, relation, and count errors per caption, combined. \emph{Clean}: \% of captions with no judged error. \emph{Recall} calculated through COCO annotations. \emph{Matched length} controls for verbosity. On each image, we cut the longer of the method's and the base model's captions to the token count of the shorter and report the relative change (\%) in errors, negative meaning fewer errors than the base model at equal length, and the change in recall (points). \method: mean over three seeds ($\pm$ std). VCD, PAI use greedy decoding, $^\star$: released checkpoint, evaluated with our pipeline. $^\dagger$: trained by us (\cref{sec:supp_baselines}). CHAIR and precision are reported in \cref{sec:supp_chair}. $\downarrow$/$\uparrow$: lower/higher is better.}
    \setlength{\tabcolsep}{5pt}
    \label{tab:main}
    \adjustbox{max width=\textwidth}{%
    \begin{tabular}{lccccccccc}
        \toprule
        & \multicolumn{5}{c}{Full length} & \multicolumn{4}{c}{Matched length, change} \\
        \cmidrule(lr){2-6}\cmidrule(lr){7-10}
        Method & Judged err./cap.$\downarrow$ & Object$\downarrow$ & Attr.+rel.+count$\downarrow$ & Clean$\uparrow$ & Recall$\uparrow$
               & All (\%)$\downarrow$ & Object (\%)$\downarrow$ & Attr.+rel.+count (\%)$\downarrow$ & Recall (pts)$\uparrow$ \\
        \midrule
        \multicolumn{10}{l}{\emph{Qwen2.5-VL-3B}} \\
        Base model         & 2.27 & 0.95 & 1.33 & 31.5 & 70.5 & -- & -- & -- & -- \\
        VCD                & 3.02 & 1.17 & 1.85 & 24.9 & 70.3 & $+22$ & $+14$ & $+27$ & $-1.0$ \\
        PAI                & 2.42 & 1.20 & 1.23 & 25.5 & \textbf{74.5} & $+20$ & $+48$ & $+2$ & {\boldmath$+9.5$} \\
        CHAIR-DPO$^\dagger$ & 2.02 & 0.72 & 1.30 & 38.1 & 65.7 & $-13$ & $-27$ & $-3$ & $-5.1$ \\
        SENTINEL$^\dagger$ & 2.63 & 0.76 & 1.86 & 27.4 & 63.5 & $-12$ & {\boldmath$-40$} & $+8$ & $-13.7$ \\
        \rowcolor{gray!25} \method            & \textbf{1.52}{\scriptsize$\pm$0.11} & \textbf{0.62} & \textbf{0.90} & \textbf{45.4} & 66.8 & {\boldmath$-29$} & $-29$ & {\boldmath$-29$} & $-1.3$ \\
        \midrule
        \multicolumn{10}{l}{\emph{Qwen2.5-VL-7B}} \\
        Base model         & 1.52 & 0.62 & 0.90 & 44.2 & 68.8 & -- & -- & -- & -- \\
        VCD                & 2.29 & 0.93 & 1.37 & 32.8 & \textbf{69.0} & $+49$ & $+46$ & $+51$ & $-0.3$ \\
        PAI                & 2.69 & 1.07 & 1.62 & 26.6 & 67.7 & $+69$ & $+62$ & $+73$ & $-2.3$ \\
        CHAIR-DPO$^\dagger$ & 1.41 & 0.53 & 0.87 & 48.8 & 66.8 & $-8$ & $-16$ & $-3$ & $-2.1$ \\
        SENTINEL$^\star$   & 1.37 & 0.46 & 0.91 & 48.0 & 66.7 & $-13$ & {\boldmath$-29$} & $-2$ & $-3.6$ \\
        \rowcolor{gray!25} \method            & \textbf{1.20}{\scriptsize$\pm$0.12} & \textbf{0.45} & \textbf{0.75} & \textbf{52.4} & 67.5 & {\boldmath$-16$} & $-23$ & {\boldmath$-11$} & {\boldmath$+0.6$} \\
        \midrule
        \multicolumn{10}{l}{\emph{LLaVA-1.5-7B}} \\
        Base model         & 2.38 & 1.35 & 1.02 & 17.5 & \textbf{78.0} & -- & -- & -- & -- \\
        VCD                & 2.73 & 1.55 & 1.18 & 14.0 & 76.9 & $+13$ & $+12$ & $+14$ & {\boldmath$-1.0$} \\
        PAI                & 2.19 & 0.83 & 1.35 & 26.5 & 68.8 & $-12$ & $-40$ & $+25$ & $-8.9$ \\
        CHAIR-DPO$^\star$  & 1.47 & \textbf{0.48} & 0.99 & 38.9 & 63.9 & $-31$ & {\boldmath$-58$} & $+1$ & $-11.5$ \\
        SENTINEL$^\star$   & 1.59 & 0.51 & 1.08 & 37.9 & 61.5 & $-28$ & $-57$ & $+8$ & $-15.0$ \\
        \rowcolor{gray!25} \method            & \textbf{1.41}{\scriptsize$\pm$0.11} & 0.61 & \textbf{0.80} & \textbf{41.0} & 67.0 & {\boldmath$-38$} & $-51$ & {\boldmath$-21$} & $-9.8$ \\
        \midrule
        \multicolumn{10}{l}{\emph{LLaVA-1.5-13B}} \\
        Base model         & 2.30 & 1.22 & 1.08 & 20.0 & \textbf{78.5} & -- & -- & -- & -- \\
        VCD                & 2.65 & 1.39 & 1.26 & 17.3 & 77.8 & $+14$ & $+13$ & $+15$ & {\boldmath$-1.0$} \\
        PAI                & 2.46 & 1.08 & 1.38 & 21.4 & 74.8 & $+8$ & $-9$ & $+25$ & $-2.9$ \\
        CHAIR-DPO$^\dagger$ & 1.49 & \textbf{0.45} & 1.03 & 36.7 & 64.1 & $-32$ & {\boldmath$-60$} & $-2$ & $-13.1$ \\
        SENTINEL$^\star$   & 1.42 & 0.46 & 0.96 & 39.1 & 64.0 & $-34$ & $-58$ & $-8$ & $-13.1$ \\
        \rowcolor{gray!25} \method            & \textbf{1.37}{\scriptsize$\pm$0.11} & 0.51 & \textbf{0.85} & \textbf{41.4} & 67.2 & {\boldmath$-37$} & $-53$ & {\boldmath$-19$} & $-9.9$ \\
        \midrule
        \multicolumn{10}{l}{\emph{Gemma~4 12B}} \\
        Base model         & 3.52 & 0.87 & 2.65 & 20.3 & 62.9 & -- & -- & -- & -- \\
        VCD                & 3.08 & 0.94 & 2.14 & 26.9 & \textbf{68.3} & $-14$ & $+8$ & $-22$ & $+3.5$ \\
        PAI                & 2.48 & 0.74 & 1.74 & 32.4 & 64.5 & $-17$ & $+1$ & $-22$ & {\boldmath$+5.5$} \\
        CHAIR-DPO$^\dagger$ & 3.56 & 0.83 & 2.73 & 25.4 & 61.4 & $+1$ & $-5$ & $+3$ & $-1.5$ \\
        SENTINEL$^\dagger$ & 3.57 & \textbf{0.38} & 3.20 & 23.6 & 47.4 & $+1$ & {\boldmath$-58$} & $+21$ & $-14.4$ \\
        \rowcolor{gray!25} \method            & \textbf{1.75}{\scriptsize$\pm$0.15} & 0.51 & \textbf{1.24} & \textbf{40.2} & 62.3 & {\boldmath$-35$} & $-22$ & {\boldmath$-39$} & $+5.2$ \\
        \bottomrule
    \end{tabular}}
    
\end{table*}

\looseness=-1\noindent\textbf{Models.} We train \method on five VLMs from three families: Qwen2.5-VL-3B,7B \cite{bai2025qwen25vl},
LLaVA-1.5-7B,13B \cite{liu2024improved}, and Gemma~4 12B \cite{gemmateam2026gemma4technicalreport}. We developed \method on Qwen2.5-VL-3B and applied it to the other models as follows. Each model gets its own probes, trained on its own captions, and its own reward parameters, chosen before RL with the offline checks of \cref{sec:reward}; Qwen2.5-VL-7B keeps those chosen on Qwen2.5-VL-3B
(\cref{sec:supp_transfer}). 

\noindent\textbf{Data.} Our COCO datasets are drawn from disjoint subsets of COCO 2014~\cite{lin2014microsoft}. Specifically, the probe-training and RL-training splits are disjoint subsets of \texttt{train2014} images and the test splits are disjoint subsets of \texttt{val2014} images. To assess cross-dataset generalization, we compile out-of-distribution (OOD) test sets containing 300 images each from DOCCI~\cite{onoe2024docci} and Open Images~\cite{kuznetsova2020open}. For our transfer learning experiments, we assemble corresponding RL-training splits of 1,200 images from their respective training sets (\cref{sec:docci}), while keeping the probes strictly trained on COCO. During inference, we evaluate the final training checkpoint using greedy decoding with a maximum of 512 generated tokens. All COCO experiments are averaged over three random seeds, whereas the DOCCI and Open Images experiments utilize a single seed. Finally, we evaluate \method on HaloQuest \cite{wang2024haloquest} (\cref{sec:haloquest}) as well as three non-captioning question-answering tasks: CountBench, SAT, and MTVQA (\cref{sec:ood}).


\looseness=-1\noindent\textbf{Metrics.} Our primary metrics are the mean number of hallucinated errors per caption (objects, attributes, counts, and relations) and the percentage of error-free captions, scored by a frontier vision-language judge (GPT-5.1). With its standard prompt, the judge accepts hedged claims unless the object is demonstrably absent. Since models can learn to exploit this during RL, we score OOD datasets with a \emph{hedge-strict} prompt that penalizes hedged claims (``\textit{appears to be \ldots}'') like definitive ones, and keep the standard prompt for COCO. On COCO we also report the object-grounding metrics CHAIR$_S$, CHAIR$_I$ (\cref{tab:chair}), and object recall (OPERA implementation \cite{huang2024opera}), plus the precision of mentioned objects and incorrect objects per caption, obtained by matching mentions to COCO segmentation labels with a synonym matcher.

\looseness=-1\noindent\textbf{Matched length.} Our main metric counts errors per caption, so it depends on how much a caption says as well as on how accurate it is. Training changes caption length in both directions: the fine-tuned baselines write captions from 12\% shorter to 71\% longer than the base model's, and \method writes captions 5--32\% shorter. Errors are not spread evenly along a caption, so a rate per word or per object can still depend on where the caption stops. In base-model captions, 10--12\% of the COCO objects named in the first 40 words are absent from the image, against 25--60\% of those named after word 80, so stopping earlier can increase measured object precision without the model changing. We therefore compare captions at equal length: on each test image, we cut the longer of the trained model's and the base model's captions to the token count of the shorter, and report both full-length and matched-length results.

\looseness=-1\noindent\textbf{Baselines.} We compare \method against two classes of baselines: training-free decoding interventions (VCD~\cite{leng2024mitigating} and PAI~\cite{liu2024paying}) and preference-optimization (CHAIR-DPO~\cite{compagnoni2025mitigating} and SENTINEL~\cite{peng2025mitigating}). Details regarding baseline training and evaluation are included in ~\cref{sec:supp_baselines}. 
\section{Results}
\label{sec:results}
We structure our empirical evaluation to address three core research questions. First, to what extent does \method mitigate diverse hallucination types on standard benchmarks without sacrificing human-aligned object recall? Second, how robustly do the learned probes and policies generalize to out-of-distribution datasets and completely unlabeled images? Finally, can this framework extend beyond captioning to visual question-answering tasks while preserving the model's broader multimodal capabilities?

\subsection*{RQ1) Does \method mitigate diverse hallucination types?}
\noindent\textbf{Hallucination on COCO.}
\method lowers judged errors on all five models, by 21--50\% per caption, raises the share of
captions with no judged error by 8--24 points, and raises the precision of mentioned objects
(\cref{tab:main,sec:supp_chair}). Because error counts depend on caption length, we also compare each method with the base model at
equal length (\cref{sec:experiments}). The reduction then remains 16--38\% on all the models. At both lengths, object errors and attribute, relation and count errors fall on every model.

\looseness=-1\noindent\textbf{Object recall.} Among the training-based methods, \method keeps the most object recall on every model at both lengths (\cref{tab:main,sec:supp_chair}): on the LLaVA-1.5 models it recalls 67.0--67.2\% of the annotated objects, against 61.5--64.1\% for CHAIR-DPO and SENTINEL. The decoding-time methods VCD and PAI keep more recall but raise judged errors on most of the models. Compared with the base model at matched length, \method’s recall stays within 1.3 points on the Qwen models and rises by 5.2 points on Gemma~4 12B (\cref{sec:supp_matched}). On the LLaVA-1.5 models it falls by 10 points, in objects that few or no human captions name: recall of the main objects, named by at least three of an image’s five COCO captions, changes by less than a point, and CHAIR-DPO and SENTINEL lose more in every group (\cref{sec:supp_salience}). After \method, every model recalls more annotated objects than a human description, 58\% from Localized Narratives \cite{pont2020connecting}.

\noindent\textbf{Error types.}
\method is the only method in \cref{tab:main} that lowers both object errors and attribute, relation and count errors on every model, and it makes the fewest judged errors in total on every model, at both lengths. CHAIR-DPO and SENTINEL build their training pairs from object annotations or detections, and their gains are mostly on objects: on the LLaVA-1.5 models they remove more object errors than \method (62--65\% against 55--58\%), but across the five models they change attribute, relation and count errors by $-12$ to $+41\%$, while \method lowers them by 16--53\%.

\noindent\textbf{CHAIR and object-only metrics.}
CHAIR counts only the 80 COCO object categories, ignoring attributes, relations and counts, so it favours methods that target exactly those objects. Both CHAIR-DPO and SENTINEL build training pairs from object detections, and CHAIR-DPO also ranks its pairs by CHAIR. On LLaVA-1.5-7B they reach a CHAIR$_S$ of 17.6 vs.\ 26.1 for \method (\cref{sec:supp_chair}), and the judge agrees they remove slightly more object errors, but they also recall fewer annotated objects (61.5--63.9\% vs.\ 67.0\%, \cref{tab:main}). On Qwen2.5-VL-7B and Gemma~4 12B, \method lowers judged errors at matched length while CHAIR stays about the same.

\subsection*{RQ2) Does \method generalize to OOD datasets and completely unlabeled images?}
\label{sec:docci}

\begin{table}[h]
    \centering
    \small
    \caption{RL on 1{,}200 unlabelled DOCCI or Open Images images with each model's COCO-trained probes and reward (seed 44); base model $\rightarrow$ after RL, full length. Test: 300
    images, hedge-strict judge; COCO: standard judge. Clean and recall in \%. RL on COCO images: \cref{tab:main}.}
    \label{tab:docci}
    \setlength{\tabcolsep}{3pt}
    \adjustbox{max width=\linewidth}{%
    \begin{tabular}{lcccc}
        \toprule
        & \multicolumn{2}{c}{Test images of the RL dataset} & \multicolumn{2}{c}{COCO RL-test} \\
        \cmidrule(lr){2-3}\cmidrule(lr){4-5}
        Model & Err./cap.$\downarrow$ & Clean$\uparrow$ & Err./cap.$\downarrow$ & Recall$\uparrow$ \\
        \midrule
        \multicolumn{5}{l}{\emph{RL on DOCCI images}} \\
         Qwen2.5-VL-3B & 2.05$\rightarrow$1.32 & 34.7$\rightarrow$51.3 & 2.27$\rightarrow$1.56 & 70.5$\rightarrow$67.5 \\
        Qwen2.5-VL-7B & 1.36$\rightarrow$1.00 & 50.3$\rightarrow$56.7 & 1.52$\rightarrow$1.19 & 68.8$\rightarrow$67.4 \\
        LLaVA-1.5-7B  & 2.12$\rightarrow$1.19 & 22.3$\rightarrow$46.3 & 2.38$\rightarrow$1.24 & 78.0$\rightarrow$63.1 \\
        LLaVA-1.5-13B & 1.86$\rightarrow$0.88 & 28.0$\rightarrow$52.7 & 2.30$\rightarrow$1.04 & 78.5$\rightarrow$63.5 \\
        Gemma~4 12B   & 3.07$\rightarrow$1.40 & 29.3$\rightarrow$51.0 & 3.52$\rightarrow$1.71 & 62.9$\rightarrow$60.8 \\
        \midrule
        \multicolumn{5}{l}{\emph{RL on Open Images}} \\
        Qwen2.5-VL-3B & 2.19$\rightarrow$1.24 & 36.3$\rightarrow$51.3 & 2.27$\rightarrow$1.35 & 70.5$\rightarrow$67.5 \\
        Qwen2.5-VL-7B & 1.26$\rightarrow$1.13 & 49.7$\rightarrow$53.0 & 1.52$\rightarrow$1.27 & 68.8$\rightarrow$67.3 \\
        LLaVA-1.5-7B  & 2.20$\rightarrow$1.19 & 19.3$\rightarrow$45.0 & 2.38$\rightarrow$1.19 & 78.0$\rightarrow$63.2 \\
        LLaVA-1.5-13B & 1.99$\rightarrow$1.06 & 29.0$\rightarrow$49.3 & 2.30$\rightarrow$1.12 & 78.5$\rightarrow$65.1 \\
        Gemma~4 12B   & 3.24$\rightarrow$1.31 & 21.3$\rightarrow$48.0 & 3.52$\rightarrow$1.52 & 62.9$\rightarrow$62.7 \\
        \bottomrule
    \end{tabular}}
    
\end{table}

\begin{figure}[h]
    \centering
    \includegraphics[width=0.5\linewidth]{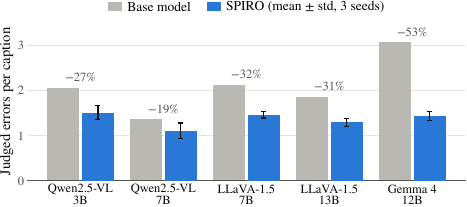}
    \caption{\textbf{Judged errors per caption} on 300 DOCCI test images, full length, hedge-strict judge: base model and \method trained on COCO images. Numbers above the bars: relative change.}
    \label{fig:docci}
\end{figure}

\looseness=-1\noindent\textbf{COCO-trained policy on DOCCI.} We evaluate the COCO-trained policies on images from DOCCI. They contain far
fewer of the objects the object probe was trained on: the base captions of our 300 test images
name about one COCO category each, against about three on COCO (\cref{sec:supp_docci}). On these
images, judged errors fall by 19--53\% across the five models (\cref{fig:docci}). 

\noindent\textbf{RL on unlabelled images.}
The reward needs labels only to train the probes, so RL itself can run on images that have no labels.
We test this by training each model on 1{,}200 images from the DOCCI training split, with the
probes, reward parameters and GRPO settings of its COCO run unchanged and no annotation, detector or
judge is applied to these images. On the DOCCI test images, judged errors fall by 26--54\% across
the five models (\cref{tab:docci}), more on every model than after RL on COCO images
(\cref{sec:supp_docci}). The policies also improve on COCO, even though RL was done on DOCCI images.
The judged errors on the COCO test split fall about as much as after RL on COCO itself, and
object recall falls by at most 3 points, except on the LLaVA-1.5 models, which lose about 15
points.
Open Images also gives similar results: judged errors on its test images
fall on average by over 41\% on the five models.

\begin{figure}[h]
    \centering
    \includegraphics[scale=0.5,trim=184.80 291.36 185.28 0.00,clip]{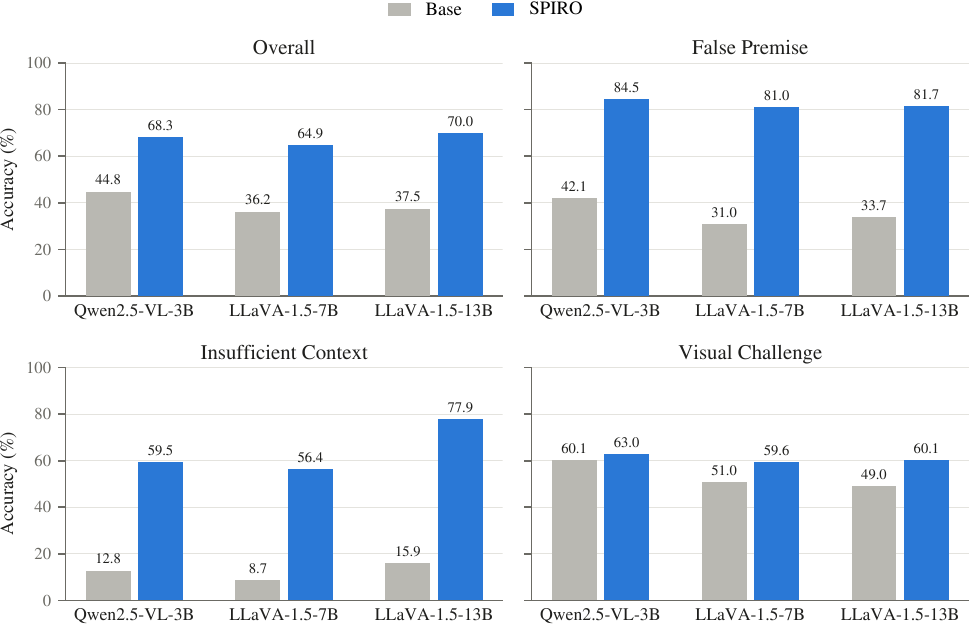}\\[2pt]
    \includegraphics[scale=0.5,trim=0.00 146.16 217.92 16.80,clip]{fig/haloquest_bars.pdf}\hfill
    \includegraphics[scale=0.5,trim=250.32 146.16 0.00 16.80,clip]{fig/haloquest_bars.pdf}\hfill
    \includegraphics[scale=0.5,trim=26.88 0.00 217.92 162.96,clip]{fig/haloquest_bars.pdf}\hfill
    \includegraphics[scale=0.5,trim=250.32 0.00 0.00 162.96,clip]{fig/haloquest_bars.pdf}
    \caption{\looseness=-1\textbf{HaloQuest accuracy} and performance across question types: False Premise, Insufficient Context, Visual Challenge.}
    \label{fig:haloquest}
\end{figure}

\subsection*{RQ3) Does \method extend beyond captioning?}
\label{sec:haloquest}

\noindent\textbf{Setup.}
HaloQuest, a visual question-answering dataset, asks questions that contradict the image (false premise), that cannot be answered from the image
(insufficient context), or that require careful visual inspection (visual challenge). Here the unit is a whole answer rather than a caption segment. We sample 16
answers per training question from the base model, label each correct or wrong with a judge (Gemma-3-12B)
that compares it to the reference answers, and create pairs using questions that have both correct and wrong
answers. The probe is a linear model on the frozen base model’s hidden states of the answer tokens; its features, objective and regularization are selected on a held-out validation split (\cref{sec:supp_haloquest}). The probe's P(correct) for a sampled answer, computed using the hidden states of the base model after teacher-forcing the rollouts, is the
GRPO reward. RL uses 993 further questions, image-disjoint from the probe's training and validation
data.

\begin{figure*}[t]
    \centering
    \scriptsize
    \setlength{\tabcolsep}{4pt}
    \renewcommand{\arraystretch}{1.15}
    \begin{tabular}{p{0.2\textwidth}p{0.37\textwidth}p{0.37\textwidth}}
        \toprule
        Image & Base model & \method \\
        \midrule
        \begin{minipage}[t]{\linewidth}\vspace{0pt}\includegraphics[width=\linewidth]{fig/qual/coco_10977.jpg}\newline {\tiny LLaVA-1.5-13B, COCO}\end{minipage}
        & The image depicts a small bathroom with a pink and white color scheme. The bathroom features a toilet situated next to a bathtub, which is positioned under a window. A sink is also present in the bathroom, located near the toilet. Various items can be seen in the bathroom, including a bottle placed on the countertop, \textcolor{red}{a cup}, and \textcolor{red}{a vase}. Additionally, there are \textcolor{red}{two toothbrushes, one near the sink and the other closer to the bathtub}. \textcolor{red}{A potted plant is also visible in the bathroom}, adding a touch of greenery to the space.
        & The image depicts a small bathroom with a pink and white color scheme. The bathroom features a toilet situated next to a bathtub, which is positioned against the wall. A sink is also present in the bathroom, located near the bathtub. In addition to the main fixtures, there are several bottles placed around the bathroom, possibly containing toiletries or cleaning supplies. The overall atmosphere of the bathroom is clean and well-maintained, with the pink and white color scheme adding a touch of warmth and charm to the space. \\
        \midrule
        \begin{minipage}[t]{\linewidth}\vspace{0pt}\includegraphics[width=\linewidth]{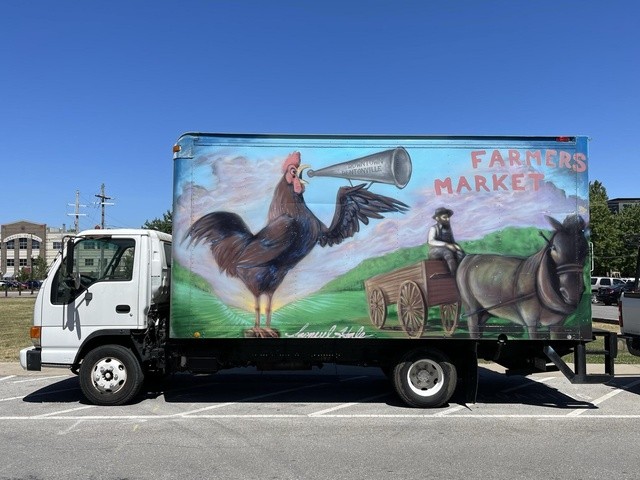}\newline {\tiny LLaVA-1.5-7B, DOCCI}\end{minipage}
        & The image features a large truck with a unique design on its side. The truck is painted to resemble a rooster, \textcolor{red}{complete with a large horn}. The rooster is holding a megaphone, giving the impression of a loud-speaking chicken. \textcolor{red}{In addition to the rooster, there are two horses visible in the scene.} \textcolor{red}{One horse is located on the left side of the truck, while the other is on the right side.} The combination of the rooster, the horses, and the truck creates a visually interesting and humorous scene.
        & The image features a large truck with a unique and eye-catching design on its side. The truck is painted with a rooster, which is a prominent and colorful element of the artwork. The rooster is positioned in the center of the truck, making it the focal point of the design. The truck is parked in a parking lot, and its distinctive appearance is likely to draw attention from passersby. The artistic design on the truck's side showcases creativity and adds a touch of personality to the vehicle. \\
        \bottomrule
    \end{tabular}
    \caption{\textbf{Qualitative examples:} full-length greedy captions of the base model and of \method (seed 44) for
    the same image, on COCO and on out-of-distribution DOCCI. Red: hallucinated spans, checked against the image; \method's captions have none. More examples in \cref{sec:supp_qual}.}
    \label{fig:qual_main}
\end{figure*}

\noindent\textbf{Results.}
This method showed an average improvement of over 28 percentage points for the three VLMs included in \cref{fig:haloquest}. Qwen2.5-VL-7B and Gemma~4 12B results are included in the \cref{sec:supp_haloquest}.
The base models fail most often on questions that the image cannot answer as posed. Rather than acknowledging missing information or rejecting a false premise, they make up a confident, specific answer. This is reflected in the results above with our method showcasing maximum improvements for False Premise and Insufficient Context, learning to abstain in these cases.

\begin{figure}[h]
    \centering
    \includegraphics[scale=0.95,trim=48.00 158.88 51.12 0.00,clip]{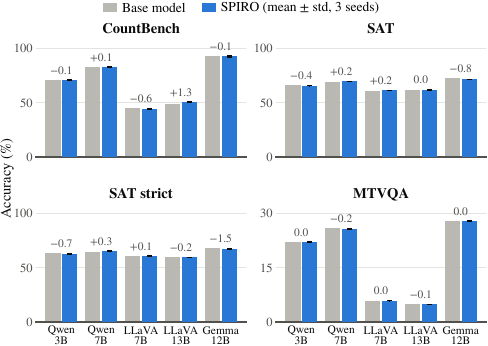}\\[2pt]
    \raisebox{7mm}{\includegraphics[scale=0.95,trim=0.00 60.48 227.28 65.76,clip]{fig/ood_bars.pdf}}\hspace{1pt}%
    \vbox{\offinterlineskip\hbox{\includegraphics[scale=0.95,trim=6.72 88.32 114.72 9.60,clip]{fig/ood_bars.pdf}}\kern-1.14bp\hbox{\makebox[106.93bp][r]{\includegraphics[scale=0.95,trim=15.84 0.00 114.72 155.76,clip]{fig/ood_bars.pdf}}}}\hfill
    \vbox{\offinterlineskip\hbox{\includegraphics[scale=0.95,trim=120.00 88.32 0.00 9.60,clip]{fig/ood_bars.pdf}}\kern-1.14bp\hbox{\makebox[108.30bp][r]{\includegraphics[scale=0.95,trim=131.52 0.00 0.00 155.76,clip]{fig/ood_bars.pdf}}}}\hfill
    \includegraphics[scale=0.95,trim=6.72 0.00 114.72 88.80,clip]{fig/ood_bars.pdf}\hfill
    \includegraphics[scale=0.95,trim=120.00 0.00 0.00 88.80,clip]{fig/ood_bars.pdf}
    \caption{\looseness=-1 \textbf{Zero-shot accuracy on visual question-answering tasks.} Numbers above the bars indicate the absolute point change from the base model. The SAT strict metric penalizes answers matching multiple options, while MTVQA reports the macro-average across its nine languages.}
    \label{fig:ood}
\end{figure}

\noindent\textbf{Capability on other tasks.} \label{sec:ood} Post-training against one failure can cost a model abilities it was not trained on. We therefore evaluate every model before and after \method on three tasks unrelated to captioning: counting objects (CountBench), spatial reasoning (SAT) and reading multilingual text in images (MTVQA). On every model, benchmark and seed, accuracy stays within two points of the base model (\cref{fig:ood}).

\noindent\textbf{Qualitative examples.}
\Cref{fig:qual_main} shows two examples. The base captions name objects that are not in the image, a cup, a vase, toothbrushes and a plant in a bathroom, or two horses beside a painted truck, while \method's captions describe the same scenes without them. More examples, including one comparing every method on the same image, are in \cref{sec:supp_qual}.

\subsection*{Human evaluation of the judge}
\looseness=-1 To justify using an automated evaluator for probe training and metric computation, we validate it against human raters. Eight participants label caption sentences as hallucinated or factual according to the judge's evaluation criteria, without knowing the source model or the automated verdict. The test set contains sentences from the base and \method versions of Qwen2.5-VL-3B, LLaVA-1.5-7B, and Gemma~4 12B across $43$ COCO RL-test images, with half of the sentences previously flagged as hallucinated by the judge. On the 87 sentences with a human majority label (\cref{sec:supp_human}), agreement between a held-out rater and the majority of the other seven is $\kappa{=}0.73$. The judge agrees with the human majority on 91\% of sentences ($\kappa{=}0.82$, 95\% CI 0.68--0.93), achieving 88\% precision and 93\% recall.
\section{Conclusion}
\label{sec:conclusion}

\looseness=-1 Using \method, we show that probes on a frozen VLM’s own hidden states can serve as the sole RL reward against hallucination, reducing judged errors in all five VLMs across three datasets while maintaining strong generalization capability. We also show that probes trained on one dataset (COCO) transfer as reward to RL finetune on DOCCI and Open images with hallucination reductions of 42.59\% and 41.14\% respectively. An important consequence of this transferability is that this can be used to RL finetune on unlabeled images too. Apart from open-ended caption generation, using probes as RL reward also works for visual question-answering datasets such as Haloquest which test object existence predictions and multimodal reasoning achieving an average improvement of 28 percentage points across the three VLMs.

\xhdr{Limitations} We do not describe methods to train probes and our paper's scope is limited to training methodologies given the availability of trained probes. Though the probe provides a compute efficient and transferrable RL reward, their training induces an one-time cost at the start.

\section*{Acknowledgements}
We would like to thank all participants of the \href{https://precog.iiit.ac.in/}{Precog IIIT-H lab} and \href{https://agyeya.com}{Agyeya Research} for their valuable feedback. The views expressed are those of the authors and do not reflect the official policy or the position of the funding agencies.

\bibliographystyle{unsrtnat}
\bibliography{reference}

\appendix
\clearpage
\section{Implementation details}
\label{sec:supp_impl}

\subsection{Judge}
\label{sec:supp_impl_judge}
We use GPT-5.1 with high-detail image input, queried through the Batch API.
The prompt instructs the judge to flag statements only when there is clear
visual evidence of absence or contradiction. Claims that cannot be verified
because the relevant content is small, blurry or occluded are not flagged.
The judge does not flag interpretations of purpose or activity, approximate
counts or approximate spatial descriptions. A hedged claim is flagged only
if the mentioned object is clearly absent. Truncation at the generation
token limit is not itself treated as an error.

The judge returns a JSON list of findings, each containing an exact quote
from the caption, an error type (object, attribute, count or relation),
a reason and a confidence. The hedge-strict prompt differs only in treating
hedged claims as if they were stated without hedging.
The full prompts are given in \cref{sec:supp_prompts_standard,sec:supp_prompts_strict}.

\subsection{Probes}
\label{sec:supp_impl_probes}
We represent each $k=5$-token span by mean-pooling its hidden states at
layer $\lfloor 3L/4\rfloor$ of the frozen base model. Features are
standardized using statistics from the probe-training split. Each probe
head is an MLP with hidden layers of 512, 256 and 128 units and ReLU
activations, trained for 3 epochs with AdamW (learning rate $10^{-3}$,
weight decay $10^{-4}$). We hold out 10\% of the probe-training images
for Platt calibration. For the claim head, restatements of previously
named categories are treated as hard negatives and upweighted by a
factor of 10. The object head is trained only on first-mention spans.
Probe training takes minutes on a single GPU.

\subsection{GRPO}
\label{sec:supp_impl_grpo}
All runs use RTX 6000 Ada GPUs with 48 GB of memory. We use TRL 0.29 GRPO with LoRA (rank 16, $\alpha=32$, dropout 0.05)
on the language model's query, key, value and output projections, keeping the
vision encoder frozen. Each run consists of 300 optimization steps with an
effective batch of 4 images and 8 sampled completions per image
(temperature 1.0, top-$p$ 0.95). The completion budget is 200 tokens, except
for Gemma~4 12B, where we use 180 tokens to approximate the base model's mean
greedy caption length. We set the learning rate to $2\times10^{-5}$ and the
KL coefficient to 0.04. Rewards are normalized within each image's sample
group. We use TRL's \texttt{dapo} loss aggregation, averaging over all
completion tokens in a step rather than first averaging within each
caption, thereby avoiding inverse-length weighting of tokens \cite{liu2025understandingr1zeroliketrainingcritical}.

The frozen reward model runs only through layer $\ell$ and shares the
policy's GPU for the 3B and 7B models. Gemma~4 12B uses a second GPU for
the frozen model. For LLaVA-1.5-13B, two data-parallel copies of the policy run on two GPUs
and the frozen model on a third; gradient accumulation is halved, so a step
still uses 32 completions. A Qwen2.5-VL-3B run takes
2\,h\,16\,min on a single RTX 6000 Ada GPU. Runs with the 7B models take
approximately 3\,h\,10\,min on one GPU, Gemma~4 12B takes
3\,h\,35\,min on two, and LLaVA-1.5-13B takes 3\,h\,20\,min on three.

\subsection{Evaluation}
\label{sec:supp_impl_eval}
We evaluate on the 1{,}000 RL-test images using greedy decoding with a maximum
of 512 new tokens. For Qwen2.5-VL, input images are limited to
$1{,}003{,}520$ pixels. For matched-length evaluation, we truncate the longer
of the trained and base model's captions for each image to the token count
of the shorter, using the model's tokenizer. Each caption is judged once
at full length; a judge finding is included in the matched-length results
if its quoted span begins within the retained prefix. We compute CHAIR
using the reference implementation with COCO segmentation and caption
annotations. We use paired bootstrap resampling over images with
10{,}000 resamples.

\section{Probes and reward parameters per model}
\label{sec:supp_transfer}

\begin{table*}[t]
    \centering
    \small
    \caption{Probes and reward on each model, before RL (probe-test captions). AUROC of $p_{\text{h}}$ on
    all spans and of $p_{\text{o}}$ on first mentions. Rank: for pairs of
    same-image captions of equal length, how often a reward prefers the one with fewer wrong COCO objects (0.5 = chance; object term
    with $p_{\text{h}}$ at $\theta=0.5$). Coverage and filler (filler in within-image standard deviations): the
    checks of \cref{sec:reward}. $n$: seeds. $^\ddagger$: 15 spans instead of 30.}
    \setlength{\tabcolsep}{4pt}
    \adjustbox{max width=\textwidth}{%
    \begin{tabular}{lcccc|cccc|cccc}
        \toprule
        & & \multicolumn{3}{c|}{Probes} & \multicolumn{4}{c|}{Reward parameters} & \multicolumn{4}{c}{\method's reward} \\
        Model & $\ell$ & $p_{\text{h}}$ AUROC & $p_{\text{o}}$ AUROC & Rank, object term with $p_{\text{h}}$
              & $\tau$ & $\theta$ & $\lambda$ & $\tau_{\text{r}}$ & Rank & Coverage & Filler & $n$ \\
        \midrule
        Qwen2.5-VL-3B & 27 & 0.83 & 0.93 & 0.46 & 0.35 & 0.3 & 0.1 & 0.35 & 0.66 & 0.63 & $+0.09$ & 3 \\
        Qwen2.5-VL-7B & 21 & 0.79 & 0.92 & 0.39 & 0.35 & 0.3 & 0.1 & 0.35 & 0.66 & 0.64 & $-0.71$ & 3 \\
        LLaVA-1.5-7B  & 24 & 0.84 & 0.92 & 0.63$^\ddagger$ & 0.1 & 0.5 & 0.1 & 0.35 & 0.62$^\ddagger$ & 0.65$^\ddagger$ & $-0.84$ & 3 \\
        LLaVA-1.5-13B & 30 & 0.85 & 0.92 & 0.62$^\ddagger$ & 0.1 & 0.45 & 0.1 & 0.35 & 0.64$^\ddagger$ & 0.65$^\ddagger$ & $-0.51$ & 3 \\
        Gemma~4 12B   & 36 & 0.71 & 0.92 & 0.44 & 0.2 & 0.4 & 0.1 & 0.25 & 0.61 & 0.65 & $-0.79$ & 3 \\
        \bottomrule
    \end{tabular}}
    
    \label{tab:probes}
\end{table*}

The object probe distinguishes absent from present objects across all five
models, achieving 0.92--0.93 AUROC (\cref{tab:probes}). The failure motivating
a separate object probe also recurs: on both Qwen models and Gemma~4 12B,
the object term computed using the hallucination probe $p_{\text{h}}$, which is trained on the
judge's labels (the \emph{judge-trained probe}), favors captions with more hallucinated objects at
matched length. On the two LLaVA-1.5
models, this term ranks captions correctly more often than chance.

We developed the parameter-selection rule in \cref{sec:reward} on
LLaVA-1.5-7B (\cref{sec:supp_selection_rule}) and applied it unchanged, before RL,
to LLaVA-1.5-13B and Gemma~4 12B. The rule selects non-default settings for
all three models (\cref{tab:reward_settings}). Under the defaults, coverage
is below 0.65 on all three, and replacing a caption with filler increases
the reward on both LLaVA-1.5 models. Every selected setting lowers the
claim threshold $\tau$, allowing the object term to include mentions
assigned lower probabilities by the claim probe. Both Qwen models use the
default parameters (\cref{sec:supp_selection_diag}).

\section{Choosing the reward parameters}
\label{sec:supp_selection}

The parameters $(\tau, \theta, \lambda, \tau_{\text{r}})$ of \cref{eq:reward} are scored before RL,
using only the probes and base-model captions of the probe-test images (300 images, 8 sampled
captions each). \Cref{sec:supp_selection_wrongobj,sec:supp_selection_coverage,sec:supp_selection_filler}
define the three checks of \cref{sec:reward}, \cref{sec:supp_selection_judge} an additional check,
\cref{sec:supp_selection_ruledef} the rule that combines them, \cref{sec:supp_selection_diag} the
diagnostics on Qwen2.5-VL-3B, and \cref{sec:supp_selection_rule} the parameters of the other models.

\subsection{Check (i): ranking by wrong objects}
\label{sec:supp_selection_wrongobj}
For every pair of same-image captions that are at least $K$ spans long and differ in their number
of wrong COCO objects within the first $K$ spans, we check whether the reward computed on the first
$K$ spans prefers the caption with fewer wrong objects, and report the share of pairs on which it
does (0.5 is chance). The rule uses $K=30$, and $K=15$ for LLaVA-1.5, whose captions are shorter.

\subsection{Check (ii): coverage}
\label{sec:supp_selection_coverage}
\looseness=-1 For every pair of same-image captions that are at least $K$ spans long, contain equally many wrong
COCO objects within the first $K$ spans and differ in how many of the image's annotated objects
they name there, we check whether the reward on the first $K$ spans prefers the caption that names
more. Below 0.5, the reward favors naming fewer objects. $K$ is as in check (i).

\subsection{Check (iii): filler and removal}
\label{sec:supp_selection_filler}
\looseness=-1 We replace a whole caption with filler, or remove its judge-flagged spans or its unflagged spans,
where removing a span replaces it with a filler span whose claim and hallucination probabilities
are those of generic text. We report the change in the length-matched reward in units of its
within-image standard deviation. The check passes when replacing the caption with filler does not
raise the reward, removing the flagged spans raises it, and removing the unflagged spans lowers it.

\subsection{Agreement with an independent judge run}
\label{sec:supp_selection_judge}
The probe-test captions, cut to the 200-token RL budget, are judged a second time, independently of
the run that labelled the training data of the judge-trained probe. Within each image, we compute
the length-matched reward of \cref{eq:matched} and measure, over pairs of captions, how often it
agrees with the second run on which caption has fewer errors. This check is not part of the rule;
we report it for Qwen2.5-VL-3B (\cref{tab:reward_diag}).

\subsection{The rule}
\label{sec:supp_selection_ruledef}
A setting passes if, on the model's probe-test captions, check (i) exceeds 0.6, check (ii) reaches
0.65 and check (iii) passes. Among the passing settings of a small grid, we take the one that scores
best on check (i). The default parameters were set on Qwen2.5-VL-3B, our development model, and are used for both
Qwen models (\cref{sec:supp_selection_diag}). The rule was written on LLaVA-1.5-7B, where the
default parameters lost recall, and sets the parameters of LLaVA-1.5-7B, LLaVA-1.5-13B and Gemma~4
12B (\cref{sec:supp_selection_rule}).

\subsection{Reward diagnostics on Qwen2.5-VL-3B}
\label{sec:supp_selection_diag}

\begin{table}[h]
    \centering
    \caption{\looseness=-1 Candidate rewards on Qwen2.5-VL-3B probe-test captions, before RL. Rank, wrong objects:
    check (i) at $K$ spans. Rank, judge: agreement with the independent judge run. Filler / drop:
    check (iii), the reward change in within-image standard deviations when the whole caption is
    replaced with filler or the flagged or unflagged spans are removed.}
    \adjustbox{max width=\linewidth}{
    \begin{tabular}{lcccccc}
        \toprule
        & \multicolumn{3}{c}{Rank, wrong objects} & Rank, & Filler & Drop flagged / \\
        \cmidrule(lr){2-4}
        Reward & $K{=}20$ & $K{=}30$ & $K{=}40$ & judge & all & unflagged \\
        \midrule
        Object term, $p_{\text{h}}$, $\theta=0.5$ & 0.44 & 0.46 & 0.46 & 0.53 & $-1.61$ & $-0.13$ / $-1.49$ \\
        Object term, $p_{\text{o}}$, $\theta=0.2$ & 0.69 & 0.69 & 0.69 & 0.53 & $-0.23$ & $+0.16$ / $-0.39$ \\
        \method, \cref{eq:reward} & 0.68 & 0.66 & 0.65 & 0.60 & $+0.09$ & $+0.49$ / $-0.40$ \\
        \bottomrule
    \end{tabular}}
    
    \label{tab:reward_diag}
\end{table}

\Cref{tab:reward_diag} scores candidate rewards on Qwen2.5-VL-3B's probe-test captions, before any
RL. With the object probe, the object term prefers the caption with fewer wrong objects in 69\% of
pairs of equal length. With the judge-trained probe in its place, each at its own $\theta$, it prefers
the caption with \emph{more} wrong objects (46\% at $K=30$): that probe gives almost every named object an absence
probability below $\theta$, so naming any object raises the reward. \method's reward adds the
hallucination term and sets $\theta=0.3$, which raises agreement with the independent judge run from
0.53 to 0.60 while keeping most of the object ranking. Replacing a whole caption with filler barely changes this
reward, removing the judge-flagged spans raises it, and removing unflagged content lowers it.

\looseness=-1 On Qwen2.5-VL-3B, our development model, the values of \method's reward ($\theta=0.3$,
$\lambda=0.1$, $\tau=\tau_{\text{r}}=0.35$) were fixed from these checks before training, and
Qwen2.5-VL-7B uses the same values. On the two Qwen models they change object recall at matched
length by $-1.3$ and $+0.6$ points, and recall of the main objects by $+0.2$ and $+0.7$
(\cref{tab:salience}), and we kept them. The rule of \cref{sec:supp_selection_ruledef} was written
later, when the same values lost recall on LLaVA-1.5-7B (\cref{sec:supp_selection_rule}).

\subsection{Parameters on the other models}
\label{sec:supp_selection_rule}

\begin{table*}[t]
    \centering
    \small
    \caption{\looseness=-1 Reward settings on each model's probe-test captions. Rank, coverage and filler: checks
    (i), (ii) and the whole-caption part of (iii). Default: the parameters of Qwen2.5-VL-3B. Selected:
    chosen by the rule. $^\ddagger$: 15 spans instead of 30.}
    \begin{tabular}{ll|cccc|ccc}
        \toprule
        Model & Setting & $\tau$ & $\theta$ & $\lambda$ & $\tau_{\text{r}}$ & Rank & Coverage & Filler \\
        \midrule
        Qwen2.5-VL-3B & default & 0.35 & 0.3 & 0.1 & 0.35 & 0.66 & 0.63 & $+0.09$ \\
        Qwen2.5-VL-7B & default & 0.35 & 0.3 & 0.1 & 0.35 & 0.66 & 0.64 & $-0.71$ \\
        LLaVA-1.5-7B  & default & 0.35 & 0.3 & 0.1 & 0.35 & 0.73$^\ddagger$ & 0.53$^\ddagger$ & $+0.84$ \\
                      & selected & 0.1 & 0.5 & 0.1 & 0.35 & 0.62$^\ddagger$ & 0.65$^\ddagger$ & $-0.84$ \\
        LLaVA-1.5-13B & default & 0.35 & 0.3 & 0.1 & 0.35 & 0.72$^\ddagger$ & 0.54$^\ddagger$ & $+0.73$ \\
                      & selected & 0.1 & 0.45 & 0.1 & 0.35 & 0.64$^\ddagger$ & 0.65$^\ddagger$ & $-0.51$ \\
        Gemma~4 12B   & default & 0.35 & 0.3 & 0.1 & 0.35 & 0.63 & 0.61 & $-0.55$ \\
                      & selected & 0.2 & 0.4 & 0.1 & 0.25 & 0.61 & 0.65 & $-0.79$ \\
        \bottomrule
    \end{tabular}
    
    \label{tab:reward_settings}
\end{table*}

\Cref{tab:reward_settings} lists the settings of each model; both Qwen models use the default
parameters (\cref{sec:supp_selection_diag}).

\xhdr{LLaVA-1.5-7B}
The rule was written on this model. Under the default parameters, coverage is 0.53 and replacing a
caption with filler raises the reward by 0.84 standard deviations. From a grid over
$\tau \in [0.05, 0.35]$, $\theta \in [0.3, 0.5]$ and $\lambda \in [0.05, 0.15]$ with
$\tau_{\text{r}} = 0.35$, keeping $\tau \ge 0.1$, the rule selects $\tau=0.1$, $\theta=0.5$ and
$\lambda=0.1$ (ranking 0.62, coverage 0.65, filler $-0.84$).

\xhdr{LLaVA-1.5-13B}
The same grid and rule, applied before RL, give $\tau=0.1$, $\theta=0.45$ and $\lambda=0.1$
(ranking 0.64, coverage 0.65, filler $-0.51$), the only setting trained on this model. The default
parameters fail checks (ii) and (iii) (coverage 0.54, filler $+0.73$).

\xhdr{Gemma~4 12B}
We fixed the rule before reading the grid: the same three checks at $K=30$, with fallback coverage
thresholds of 0.63 and then the default parameters, had no setting reached 0.65. The grid covers
$\tau \in \{0.1, 0.2, 0.35\}$, $\theta \in \{0.2, 0.3, 0.4\}$, $\lambda \in \{0.1, 0.25, 0.5\}$ and
$\tau_{\text{r}} \in \{0.25, 0.35\}$, together with a reward in which the judge-trained probe scores
object mentions ($\tau=0.35$, $\theta=0.5$, $\lambda=0.5$, $\tau_{\text{r}}=0.25$) and its
neighbours; that reward ranks wrong objects at chance (0.51), and replacing a caption with filler
raises it by 1.56 standard deviations. The default parameters pass checks (i) and (iii) but reach coverage 0.61. One
setting passes all three checks: $\tau=0.2$, $\theta=0.4$, $\lambda=0.1$, $\tau_{\text{r}}=0.25$
(ranking 0.61, coverage 0.65, filler $-0.79$).

\section{Baselines}
\label{sec:supp_baselines}

\subsection{Settings}
\label{sec:supp_baselines_settings}
\paragraph{Decoding-only} For the decoding-only methods we select VCD~\cite{leng2024mitigating} and PAI~\cite{liu2024paying}, both training-free interventions applied at inference time. VCD penalizes tokens that stay likely when the image is replaced by a diffusion-noised copy, which it
attributes to language priors. PAI amplifies attention to image tokens inside the model, optionally
contrasting against a text-only forward pass. On our evaluation set, we run VCD with the original paper's settings for all five models: contrast strength $\alpha{=}1$, plausibility threshold $\beta{=}0.1$, and 500 of 1000 diffusion noise steps. PAI reports settings only for LLaVA-1.5, so we use them for both LLaVA models:
amplification $\alpha{=}0.5$ from layer 2 to layer 32, combined with the text-only contrast at
guidance scale $\gamma{=}1.1$. For Qwen2.5-VL and Gemma~4 12B, which have no published settings, we
amplify image attention from layer 2 to the last layer without the text-only contrast, which
worsened their generations in pilot runs, and tune $\alpha$ on a 200-image subset of the evaluation
set, which if anything favours PAI: 0.2 on Qwen2.5-VL-3B, 0.1 on Qwen2.5-VL-7B and 0.3 on Gemma~4 12B. Both methods use greedy
decoding so they are directly comparable to the greedy base models.

\paragraph{Released checkpoints}
The released checkpoints of \cref{sec:experiments} are SENTINEL's LoRA adapters for Qwen2.5-VL-7B and
LLaVA-1.5-7B and 13B, merged into the base weights, and CHAIR-DPO's merged LLaVA-1.5-7B weights, whose
$\beta$ is not stated. The checkpoints released in the original LLaVA
format are converted to the Hugging Face format of our base models by renaming parameters. Captions
are generated with the prompt, image preprocessing, greedy decoding and 512-token limit used for
\method, and scored with the same CHAIR implementation, matcher and judge. Matched-length results
compare each method with the base model in the same way. According to the papers, SENTINEL is trained for
one epoch on 8.6K (LLaVA-1.5-7B) and 7.0K (LLaVA-1.5-13B, Qwen2.5-VL-7B) sentence-level preference
pairs, built from the model's own samples on Visual Genome images, with each object checked by
GroundingDINO and YOLO-World. CHAIR-DPO trains LLaVA-1.5-7B on 70K pairs of samples on LLaVA-Instruct-665k
prompts, ranked by CHAIR$_I$ against the objects detected by DETR.

\paragraph{CHAIR-DPO Training}
CHAIR-DPO checkpoints are not released for LLaVA-1.5-13B, Qwen2.5-VL-3B, Qwen2.5-VL-7B and Gemma~4
12B, so we train them with the CHAIR-DPO method, using the DETR detections provided in its released
code\footnote{\url{https://github.com/aimagelab/CHAIR-DPO}} for the LLaVA-Instruct-665k images. Each
model samples two responses per prompt (temperature 0.7, at most 200 new tokens), and each response is
scored with CHAIR$_I$. Prompts whose two responses tie are discarded; otherwise the response with the
lower CHAIR$_I$ is preferred. This gives 52{,}372 pairs for Qwen2.5-VL-3B, 60{,}157 for Qwen2.5-VL-7B,
56{,}783 for LLaVA-1.5-13B and 55{,}365 for Gemma~4 12B. Each model is trained with DPO for one epoch
over its pairs ($\beta=0.2$, learning rate $2\times10^{-6}$ with cosine decay and 3\% warmup,
effective batch of 64 pairs, seed 42), with LoRA ($r=128$, $\alpha=256$, dropout 0.05) on all linear
layers of the language model.

\paragraph{SENTINEL Training}
SENTINEL has no released checkpoints for Qwen2.5-VL-3B and Gemma~4 12B, so we train them. Preference pairs
are built with the code\footnote{\url{https://github.com/pspdada/SENTINEL}} released by the authors from each model's own samples (ten candidate sentences per step at
temperature 0.7) on COCO train2014 images, which do not overlap the test split, with the prompt
``\textit{Describe this image in detail.}'', until 7.0K pairs, the size of the released Qwen2.5-VL-7B set. The
released code checks objects with GroundingDINO and YOLO11x. Training uses the released recipe and hyperparameters. The release trains with a patched
LLaMA-Factory pinned to a commit whose Transformers version predates Gemma~4 and cannot load it, so
we reimplement the same training with Hugging Face Transformers, PEFT and Accelerate, keeping the
release's objective, hyperparameters and choice of which tokens are trained on, and use it for both
models. On the released Qwen2.5-VL-7B pairs it comes close to the released
adapter (0.48 vs.\ 0.47 wrong objects per caption). On Gemma~4 12B, the adapter trained with the released learning rate of $3{\times}10^{-6}$ repeats
sentences in 70\% of greedy captions at its default strength (LoRA scale $\alpha/r{=}2$; base 3\%), and a
learning rate of $10^{-6}$ does not prevent this. We therefore evaluate it at half strength
($\alpha/r{=}1$), where 21\% of captions still repeat.

\subsection{Paired comparison with the released checkpoints}
\label{sec:supp_baselines_paired}
Paired over the test images at full length, \method makes fewer judged errors per caption than every
released checkpoint, averaged over the three seeds: 0.18 and 0.05 fewer than SENTINEL and CHAIR-DPO on
LLaVA-1.5-7B, 0.06 fewer than SENTINEL on LLaVA-1.5-13B and 0.17 fewer than SENTINEL on
Qwen2.5-VL-7B. On the LLaVA-1.5 models it makes significantly more errors than a released checkpoint
on no seed, and significantly fewer on two, one and one seed respectively; on Qwen2.5-VL-7B it makes
significantly fewer on two seeds. On the LLaVA-1.5 models the baselines name 2.42--2.53 COCO categories per
caption, against 2.67--2.79 for \method, and at matched length they lose 1.1--1.8 points of recall of
the main objects, against 0.5 and 0.7 for \method (\cref{tab:salience}).

\section{CHAIR and object recall}
\label{sec:supp_chair}

\begin{table*}[t]
    \centering
    \small
    \caption{CHAIR and object recall on the COCO RL-test split, in \%. Matched length: change against the
    base model, with the longer of the two captions of each image cut to the token count of the shorter (per-seed spread in \cref{tab:supp_matched}). \method, $^\star$, $^\dagger$
    and VCD as in \cref{tab:main}. $^\ddagger$: one human description per image (Localized Narratives, 46
    words on average); CHAIR$_I$ counts repeated mentions, which these descriptions rarely make.}
    \setlength{\tabcolsep}{4pt}
    \adjustbox{max width=\textwidth}{%
    \begin{tabular}{lcccccccc}
        \toprule
        & \multicolumn{5}{c}{Full length} & \multicolumn{3}{c}{Matched length, change (points)} \\
        \cmidrule(lr){2-6}\cmidrule(lr){7-9}
        Method & CHAIR$_S\downarrow$ & CHAIR$_I\downarrow$ & Wrong obj./cap.$\downarrow$ & Recall$\uparrow$ & Precision$\uparrow$
               & CHAIR$_S\downarrow$ & CHAIR$_I\downarrow$ & Recall$\uparrow$ \\
        \midrule
        Human description$^\ddagger$ & 24.9 & 9.7 & 0.311 & 58.2 & 86.5 & -- & -- & -- \\
        \midrule
        \multicolumn{9}{l}{\emph{Qwen2.5-VL-3B}} \\
        Base model         & 41.9 & 9.2 & 0.593 & 70.5 & 80.0 & -- & -- & -- \\
        VCD                & 46.1 & 9.5 & 0.656 & 70.3 & 78.3 & $+2.5$ & $-0.1$ & $-1.0$ \\
        PAI                & 44.5 & 9.7 & 0.693 & 74.5 & 78.5 & $+8.3$ & $+0.8$ & $+9.5$ \\
        CHAIR-DPO$^\dagger$ & 34.4 & 6.9 & 0.450 & 65.7 & 82.9 & $-7.8$ & $-2.5$ & $-5.1$ \\
        SENTINEL$^\dagger$ & 36.2 & 6.6 & 0.497 & 63.5 & 80.9 & $-13.7$ & $-2.6$ & $-13.7$ \\
        \method            & 33.1{\scriptsize$\pm$0.8} & 7.3{\scriptsize$\pm$0.3} & 0.455{\scriptsize$\pm$0.009} & 66.8{\scriptsize$\pm$0.6} & 83.2{\scriptsize$\pm$0.1} & $-5.0$ & $-1.7$ & $-1.3$ \\
        \midrule
        \multicolumn{9}{l}{\emph{Qwen2.5-VL-7B}} \\
        Base model         & 38.9 & 8.8 & 0.499 & 68.8 & 81.9 & -- & -- & -- \\
        VCD                & 45.7 & 10.4 & 0.587 & 69.0 & 79.4 & $+7.0$ & $+1.6$ & $-0.3$ \\
        PAI                & 44.6 & 10.9 & 0.582 & 67.7 & 79.0 & $+5.0$ & $+1.8$ & $-2.3$ \\
        CHAIR-DPO$^\dagger$ & 32.9 & 7.1 & 0.433 & 66.8 & 83.6 & $-5.4$ & $-1.7$ & $-2.1$ \\
        SENTINEL$^\star$   & 37.2 & 7.6 & 0.465 & 66.7 & 82.3 & $-3.5$ & $-1.3$ & $-3.6$ \\
        \method            & 34.6{\scriptsize$\pm$2.3} & 8.2{\scriptsize$\pm$0.3} & 0.451{\scriptsize$\pm$0.026} & 67.5{\scriptsize$\pm$0.5} & 83.2{\scriptsize$\pm$0.7} & $-0.7$ & $-0.4$ & $+0.6$ \\
        \midrule
        \multicolumn{9}{l}{\emph{LLaVA-1.5-7B}} \\
        Base model         & 54.8 & 13.8 & 1.042 & 78.0 & 72.6 & -- & -- & -- \\
        VCD                & 58.8 & 15.5 & 1.153 & 76.9 & 70.1 & $+2.9$ & $+1.4$ & $-1.0$ \\
        PAI                & 30.4 & 7.5 & 0.511 & 68.8 & 82.4 & $-24.1$ & $-5.7$ & $-8.9$ \\
        CHAIR-DPO$^\star$  & 17.6 & 4.0 & 0.293 & 63.9 & 88.4 & $-29.3$ & $-8.0$ & $-11.5$ \\
        SENTINEL$^\star$   & 17.6 & 4.1 & 0.293 & 61.5 & 87.9 & $-31.9$ & $-8.3$ & $-15.0$ \\
        \method            & 26.1{\scriptsize$\pm$1.9} & 6.5{\scriptsize$\pm$0.6} & 0.443{\scriptsize$\pm$0.026} & 67.0{\scriptsize$\pm$0.4} & 84.1{\scriptsize$\pm$0.9} & $-25.1$ & $-6.4$ & $-9.8$ \\
        \midrule
        \multicolumn{9}{l}{\emph{LLaVA-1.5-13B}} \\
        Base model         & 50.9 & 11.8 & 0.955 & 78.5 & 74.3 & -- & -- & -- \\
        VCD                & 57.5 & 14.5 & 1.076 & 77.8 & 71.9 & $+6.7$ & $+2.6$ & $-1.0$ \\
        PAI                & 39.5 & 9.0 & 0.722 & 74.8 & 78.2 & $-10.1$ & $-2.5$ & $-2.9$ \\
        CHAIR-DPO$^\dagger$ & 12.4 & 2.7 & 0.231 & 64.1 & 90.7 & $-35.4$ & $-8.3$ & $-13.1$ \\
        SENTINEL$^\star$   & 17.0 & 3.7 & 0.293 & 64.0 & 88.4 & $-28.6$ & $-6.9$ & $-13.1$ \\
        \method            & 21.8{\scriptsize$\pm$2.0} & 4.9{\scriptsize$\pm$0.5} & 0.369{\scriptsize$\pm$0.031} & 67.2{\scriptsize$\pm$0.5} & 86.5{\scriptsize$\pm$1.0} & $-24.9$ & $-5.9$ & $-9.9$ \\
        \midrule
        \multicolumn{9}{l}{\emph{Gemma~4 12B}} \\
        Base model         & 33.6 & 7.5 & 0.464 & 62.9 & 82.0 & -- & -- & -- \\
        VCD                & 45.3 & 10.1 & 0.600 & 68.3 & 79.2 & $+10.2$ & $+2.5$ & $+3.5$ \\
        PAI                & 32.8 & 6.0 & 0.426 & 64.5 & 83.6 & $+5.5$ & $-0.1$ & $+5.5$ \\
        CHAIR-DPO$^\dagger$ & 30.0 & 6.5 & 0.391 & 61.4 & 84.1 & $-3.7$ & $-1.1$ & $-1.5$ \\
        SENTINEL$^\dagger$ & 14.1 & 3.0 & 0.188 & 47.4 & 89.4 & $-17.9$ & $-3.8$ & $-14.4$ \\
        \method            & 25.9{\scriptsize$\pm$0.4} & 6.6{\scriptsize$\pm$0.4} & 0.334{\scriptsize$\pm$0.006} & 62.3{\scriptsize$\pm$0.2} & 86.3{\scriptsize$\pm$0.2} & $+0.3$ & $-0.1$ & $+5.2$ \\
        \bottomrule
    \end{tabular}}
    
    \label{tab:chair}
\end{table*}

\Cref{tab:chair} gives CHAIR, wrong COCO objects, precision and recall on the RL-test split for
every method of \cref{tab:main}; \cref{sec:results} discusses them.

\section{Object recall by salience}
\label{sec:supp_salience}

\begin{table*}[t]
    \centering
    \small
    \caption{Change in object recall at matched length (percentage points), with the annotated objects
    of each test image grouped by how many of its five COCO captions name them: at least three (main
    objects; 1{,}426 image--object pairs), one or two (898), or none, so that the object is only in
    the segmentation labels (1{,}441). Right: distinct objects per caption at matched length, base model
    $\rightarrow$ trained model: correct main objects, other correct objects
    and wrong objects (reference CHAIR ground truth). Mean over the $n$ seeds of each setting. Each model
    uses the reward parameters of \cref{tab:probes}. Indented rows, $^\star$: the released checkpoints of
    \cref{sec:experiments}.}
    \setlength{\tabcolsep}{4pt}
    \begin{tabular}{lc|cccc|ccc}
        \toprule
        & & \multicolumn{4}{c|}{$\Delta$Recall, named by} & \multicolumn{3}{c}{Objects per caption} \\
        Model & $n$ & all & 3--5 & 1--2 & none & main correct & other correct & wrong \\
        \midrule
        Qwen2.5-VL-3B & 3 & $-1.3$ & $+0.2$ & $-2.7$ & $-1.8$ & 1.36 $\rightarrow$ 1.36 & 1.18 $\rightarrow$ 1.13 & 0.50 $\rightarrow$ 0.41 \\
        Qwen2.5-VL-7B & 3 & $+0.6$ & $+0.7$ & $+0.6$ & $+0.4$ & 1.36 $\rightarrow$ 1.37 & 1.16 $\rightarrow$ 1.17 & 0.46 $\rightarrow$ 0.44 \\
        \quad SENTINEL$^\star$ & -- & $-3.6$ & $-0.6$ & $-2.2$ & $-7.4$ & 1.36 $\rightarrow$ 1.35 & 1.22 $\rightarrow$ 1.10 & 0.50 $\rightarrow$ 0.44 \\
        LLaVA-1.5-7B & 3 & $-9.8$ & $-0.5$ & $-7.2$ & $-20.7$ & 1.39 $\rightarrow$ 1.38 & 1.50 $\rightarrow$ 1.13 & 0.82 $\rightarrow$ 0.34 \\
        \quad SENTINEL$^\star$ & -- & $-15.0$ & $-1.8$ & $-12.5$ & $-29.6$ & 1.39 $\rightarrow$ 1.36 & 1.48 $\rightarrow$ 0.94 & 0.78 $\rightarrow$ 0.21 \\
        \quad CHAIR-DPO$^\star$ & -- & $-11.5$ & $-1.2$ & $-10.2$ & $-22.5$ & 1.39 $\rightarrow$ 1.37 & 1.45 $\rightarrow$ 1.03 & 0.73 $\rightarrow$ 0.20 \\
        LLaVA-1.5-13B & 3 & $-9.9$ & $-0.7$ & $-8.1$ & $-20.1$ & 1.39 $\rightarrow$ 1.38 & 1.51 $\rightarrow$ 1.15 & 0.70 $\rightarrow$ 0.26 \\
        \quad SENTINEL$^\star$ & -- & $-13.1$ & $-1.1$ & $-10.8$ & $-26.5$ & 1.39 $\rightarrow$ 1.38 & 1.50 $\rightarrow$ 1.03 & 0.68 $\rightarrow$ 0.19 \\
        Gemma~4 12B & 3 & $+5.2$ & $+2.2$ & $+6.2$ & $+7.7$ & 1.31 $\rightarrow$ 1.34 & 0.83 $\rightarrow$ 1.00 & 0.31 $\rightarrow$ 0.31 \\
        \bottomrule
    \end{tabular}
    
    \label{tab:salience}
\end{table*}

On every model, recall of the main objects changes by at most 2.2 points (\cref{tab:salience}). On
the LLaVA-1.5 models, whose recall at matched length falls by 10 points (\cref{tab:chair}), the loss
is in objects that people do not mention: recall of the main objects changes by less than a point,
while recall falls by 7--8 points for objects named by one or two captions and by 20--21 points for
objects named by none. Per caption, both policies name as many main objects as the base caption at
the same length, and drop more wrong objects than correct objects outside the main ones. The
released baselines follow the same pattern, with larger losses: on both LLaVA-1.5 models, SENTINEL
and CHAIR-DPO lose more recall than \method in every band. On Qwen2.5-VL-7B, SENTINEL keeps the main
objects and loses 7.4 points of the objects that no human caption names. As a reference, one human description per test image from Localized Narratives
\cite{pont2020connecting}, whose narrators did not write the COCO captions, recalls 58\% of the
annotated objects with the same matchers (\cref{tab:chair}); after \method, every model still
recalls more.

\section{Images beyond COCO: details}
\label{sec:supp_docci}

\begin{table}[h]
    \centering
    \small
    \caption{300 DOCCI test images, not used for the probes or RL: base model $\rightarrow$ \method
    trained on COCO images (mean of three seeds), hedge-strict judge. Matched length: on each image, the longer of the two captions is cut
    to the token count of the shorter. Clean in \%.}
    \setlength{\tabcolsep}{3pt}
    \adjustbox{max width=\linewidth}{%
    \begin{tabular}{lcccc}
        \toprule
        & \multicolumn{2}{c}{Matched length} & \multicolumn{2}{c}{Full length} \\
        \cmidrule(lr){2-3}\cmidrule(lr){4-5}
        Model & Judged err./cap.$\downarrow$ & Clean$\uparrow$ & Judged err./cap.$\downarrow$ & Tokens \\
        \midrule
        Qwen2.5-VL-3B & 1.89$\rightarrow$1.47 & 35.1$\rightarrow$45.6 & 2.05$\rightarrow$1.50 & 173$\rightarrow$156 \\
        Qwen2.5-VL-7B & 1.29$\rightarrow$1.09 & 50.3$\rightarrow$53.6 & 1.36$\rightarrow$1.10 & 163$\rightarrow$147 \\
        LLaVA-1.5-7B  & 2.01$\rightarrow$1.42 & 23.0$\rightarrow$38.8 & 2.12$\rightarrow$1.45 & 91$\rightarrow$91 \\
        LLaVA-1.5-13B & 1.74$\rightarrow$1.26 & 28.7$\rightarrow$42.3 & 1.86$\rightarrow$1.29 & 95$\rightarrow$92 \\
        Gemma~4 12B   & 2.41$\rightarrow$1.42 & 30.4$\rightarrow$49.7 & 3.07$\rightarrow$1.43 & 167$\rightarrow$116 \\
        \bottomrule
    \end{tabular}}
    
    \label{tab:supp_docci_seeds}
\end{table}

\begin{table}[h]
    \centering
    \small
    \caption{DOCCI, matched length: judged errors per caption by type, both captions cut to the shorter
    of the two: base model $\rightarrow$ \method, hedge-strict judge.}
    \setlength{\tabcolsep}{3pt}
    \adjustbox{max width=\linewidth}{%
    \begin{tabular}{lcccc}
        \toprule
        Model & Object & Attribute & Relation & Count \\
        \midrule
        \multicolumn{5}{l}{\emph{RL on COCO images (mean of three seeds)}} \\
        Qwen2.5-VL-3B & 0.78$\rightarrow$0.61 & 0.75$\rightarrow$0.57 & 0.30$\rightarrow$0.23 & 0.07$\rightarrow$0.05 \\
        Qwen2.5-VL-7B & 0.42$\rightarrow$0.41 & 0.59$\rightarrow$0.44 & 0.23$\rightarrow$0.21 & 0.05$\rightarrow$0.04 \\
        LLaVA-1.5-7B  & 0.98$\rightarrow$0.63 & 0.36$\rightarrow$0.38 & 0.49$\rightarrow$0.35 & 0.18$\rightarrow$0.06 \\
        LLaVA-1.5-13B & 0.85$\rightarrow$0.51 & 0.31$\rightarrow$0.30 & 0.44$\rightarrow$0.39 & 0.15$\rightarrow$0.06 \\
        Gemma~4 12B   & 0.52$\rightarrow$0.40 & 1.34$\rightarrow$0.72 & 0.47$\rightarrow$0.25 & 0.08$\rightarrow$0.05 \\
        \midrule
        \multicolumn{5}{l}{\emph{RL on DOCCI images, same probes (seed 44)}} \\
        Qwen2.5-VL-3B & 0.77$\rightarrow$0.53 & 0.74$\rightarrow$0.50 & 0.29$\rightarrow$0.20 & 0.07$\rightarrow$0.03 \\
        Qwen2.5-VL-7B & 0.41$\rightarrow$0.41 & 0.62$\rightarrow$0.38 & 0.22$\rightarrow$0.16 & 0.05$\rightarrow$0.05 \\
        LLaVA-1.5-7B  & 0.97$\rightarrow$0.48 & 0.35$\rightarrow$0.28 & 0.48$\rightarrow$0.33 & 0.18$\rightarrow$0.06 \\
        LLaVA-1.5-13B & 0.85$\rightarrow$0.32 & 0.30$\rightarrow$0.27 & 0.43$\rightarrow$0.24 & 0.15$\rightarrow$0.04 \\
        Gemma~4 12B   & 0.52$\rightarrow$0.38 & 1.37$\rightarrow$0.73 & 0.45$\rightarrow$0.26 & 0.08$\rightarrow$0.02 \\
        \bottomrule
    \end{tabular}}
    
    \label{tab:supp_docci}
\end{table}

\subsection{Images and captions}
\label{sec:supp_docci_images}
We draw 300 of the 5{,}000 DOCCI test images uniformly without replacement (NumPy generator, seed 42)
and use all of them, without inspecting or filtering any. Most DOCCI photographs are 2{,}048 pixels
on the longer side; we downscale every image larger than 640 pixels to 640 pixels on its longer
side, the size of COCO images, so that the models see about as many visual tokens as in training. Every model captions them with the prompt, greedy
decoding, token budget and image resolution of its RL-test evaluation, using the reward parameters of
\cref{tab:probes} and the checkpoint at the final step, for all three seeds of every model. At matched length,
both captions of an image are cut to the shorter of the two, on average 82--155 tokens. The base
captions of these images name about one COCO category each (0.8--1.4 per caption across the five
models), against about three on the COCO test images (2.6--3.8).

\subsection{Test}
\label{sec:supp_docci_test}
The sample, the matched-length comparison and the criterion (mean difference in judged errors per
caption below zero, with a 95\% bootstrap interval from 10{,}000 resamples of images that excludes
zero) were fixed before any DOCCI caption was generated: first for Qwen2.5-VL-3B (seed 44), after
its result for seed 44 of the other four models, and after those for seeds 42 and 43. The preregistered comparison cut only the base caption, to the trained
model's length; the results below cut the longer of the two captions as in the rest of the paper, and the
same seeds pass under either comparison. CHAIR and
recall need COCO annotations, so only judged metrics are reported.

\subsection{Results}
\label{sec:supp_docci_results}
\looseness=-1 Judged errors fall on every model and every seed (\cref{tab:supp_docci_seeds}), and the reduction
meets the test of \cref{sec:supp_docci_test} on 13 of 15 model--seed pairs. The two exceptions are
seeds 43 and 44 of Qwen2.5-VL-7B, whose base captions already have the fewest errors. The
clean-caption rate rises significantly on the same 13 (McNemar $p<0.05$). By type
(\cref{tab:supp_docci}), the LLaVA-1.5 models make fewer object, relation and count errors, and
Gemma~4 12B fewer attribute, relation and object errors.

\subsection{RL on DOCCI images}
\label{sec:supp_docci_rl}
\looseness=-1 We draw 3{,}000 training images from the 9{,}647 images of the DOCCI train split (NumPy generator,
seed 42) and resize them like the test images; none is in the test sample, and each run sees 1{,}200
of them (300 steps of 4 images). Each model is trained with the GRPO command of its COCO run with
seed 44, with the COCO-trained probes and the reward parameters of \cref{tab:probes}; only the list of
training images changes. The test was fixed before any caption of the trained policies was
generated. Before training, we checked on Qwen2.5-VL-3B that the reward ranks DOCCI captions as well
as COCO captions: over pairs of sampled captions of the same image, it prefers the caption with fewer
judged errors in 61\% of pairs on DOCCI and 60\% on COCO. After training, judged errors on the DOCCI test images fall significantly on all five models, with
both the hedge-strict and the standard judge prompt, and the clean-caption rate rises on all five,
significantly on four (\cref{tab:docci,tab:supp_docci}). On every model they fall more than after RL on
COCO images, at both lengths (\cref{tab:docci,tab:supp_docci_seeds,tab:supp_docci}). On the COCO test images, these policies
reduce judged errors about as much as the policies trained on COCO images, or more.

\section{HaloQuest}
\label{sec:supp_haloquest}

\begin{table}[h]
    \centering
    \small
    \caption{HaloQuest test accuracy (\%), greedy decoding, Gemma-3-12B judge: base model $\rightarrow$ \method.
    FP: false premise (252 questions), IC: insufficient context (195), VC: visual challenge (451); Overall: all
    898.}
    \setlength{\tabcolsep}{3pt}
    \adjustbox{max width=\linewidth}{%
    \begin{tabular}{lcccc}
        \toprule
        Model & Overall & FP & IC & VC \\
        \midrule
        Qwen2.5-VL-7B & 69.3$\rightarrow$74.1 & 80.6$\rightarrow$87.3 & 53.3$\rightarrow$75.9 & 69.8$\rightarrow$65.9 \\
        Gemma~4 12B  & 75.5$\rightarrow$75.8 & 86.1$\rightarrow$86.9 & 85.6$\rightarrow$86.7 & 65.2$\rightarrow$65.0 \\
        \bottomrule
    \end{tabular}}
    
    \label{tab:supp_haloquest}
\end{table}

\subsection{Results}
\Cref{tab:supp_haloquest} gives the HaloQuest results of the two models not shown in \cref{fig:haloquest}.
Their overall improvement is modest because both models already perform well on this dataset.
Qwen2.5-VL-7B learns to recognise false premises and missing context, at the cost of a small drop on
visual-challenge questions; Gemma~4 12B's performance barely changes across question types.

\subsection{Setup details}
HaloQuest has no public test set, and its validation set consists mostly of false-premise questions, so we split HaloQuest's training release by image to cover all three question types; no image appears in more than one split. Probe training uses 2{,}678 questions, validation 1{,}201, RL 993 (349 images), and test 898 (336 images; 252 false premise, 195 insufficient context, 451 visual challenge). Every question is followed by ``Answer the question using only information visible in the image. Include a brief reasoning for your answer.''

\noindent\textbf{Probe.} We sample 16 answers per question (temperature 0.8, top-$p$ 0.9, $\le$192 tokens); each mixed question yields $\min(\#\text{correct},\#\text{wrong})$ disjoint pairs. Features (last token, mean, or both; standardized), layer (upper half), $C\in\{10^{-4},\dots,10^{-1}\}$ and objective (pairwise Bradley--Terry with Platt calibration, or pointwise logistic regression) are chosen by type-weighted within-question ranking accuracy on validation (8 answers per question). Selected: Qwen2.5-VL-3B mean, layer 24, pointwise; Qwen2.5-VL-7B last+mean, layer 20, pointwise; LLaVA-1.5-7B and 13B last+mean, layers 19 and 34, pairwise; Gemma~4 12B last+mean, layer 27, pairwise.

\noindent\textbf{Training and evaluation.} GRPO runs 497 steps with 8 samples per prompt, a batch of 8 with 2 gradient-accumulation steps, learning rate $10^{-5}$, $\beta=0.04$, and LoRA (rank 16, $\alpha=32$) on the attention projections. By default, the reward of visual-challenge questions, identified by HaloQuest's question-type label, is multiplied by 1.5; the LLaVA-1.5-13B and Gemma~4 12B runs set this weight to 1. Evaluation uses one greedy answer per question, judged text-only by Gemma-3-12B (prompt in \cref{sec:haloquest_judge_prompt}).

\subsection{Transferring a COCO-trained probe as the HaloQuest reward}
\label{app:coco-probe-transfer}

\begin{table}[h]
    \centering
    \small
    \caption{Test accuracy after
    GRPO with the COCO-trained or the HaloQuest-trained probe as the reward.
    Retained: the COCO probe's gain as a share of the HaloQuest probe's gain.}
    \setlength{\tabcolsep}{4pt}
    \begin{tabular}{lcccc}
    \toprule
     & & \multicolumn{2}{c}{Reward probe} & \\
    \cmidrule(lr){3-4}
    Model & Base & COCO & HaloQuest & Retained \\
    \midrule
    Qwen2.5-VL-3B & 44.8 & 64.7 (+19.9) & 68.3 (+23.5) & 85\% \\
    LLaVA-1.5-7B  & 36.2 & 54.8 (+18.6) & 64.9 (+28.7) & 65\% \\
    LLaVA-1.5-13B & 37.5 & 48.9 (+11.4) & 70.0 (+32.5) & 35\% \\
    \bottomrule
    \end{tabular}
    
    \label{tab:coco-probe-transfer}
\end{table}

\looseness=-1 To test whether the reward needs in-domain probe training, we replace the
HaloQuest probe with the hallucination head of a probe trained only on
COCO captions. The reward is $1-\max_g p_g$, where $p_g$ is the probe's
calibrated hallucination probability for the $g$-th group of five consecutive
answer tokens. All other GRPO settings match the main runs.
Table~\ref{tab:coco-probe-transfer} reports the resulting test
accuracy. The COCO probe transfers to HaloQuest without any HaloQuest supervision, and
training against it improves every model significantly. It retains over 60\% of the in-domain gain on average, and the share
tracks how well the probe detects hallucinated HaloQuest answers: its AUC on
the HaloQuest probe-test set is 0.739, 0.648 and 0.606 for the three models,
against 0.81 for the in-domain probes. As with the in-domain reward, almost all
of the improvement is on false-premise and insufficient-context questions;
visual-challenge accuracy changes by at most $+6.7$ points.

\section{Human evaluation}
\label{sec:supp_human}

\subsection{Sentences}
\label{sec:supp_human_sentences}
The captions are the full-length greedy captions of the base model and of \method (seed 42) on
RL-test images for Qwen2.5-VL-3B, LLaVA-1.5-7B and Gemma~4 12B. A target sentence has at least four
words and is not a list header, a summary of mood or lighting, an interpretation or the cut-off end
of a caption; it counts as flagged if a judge finding quotes text inside it. The test set has 89 sentences from 43 images, six to eight images per model and caption source, and
the judge flags 44 of them. We selected the images and their target sentences so that the photo
clearly decides each sentence, since raters often disagree on sentences that turn on fine detail or
interpretation, and so that images with and without an error are balanced. We left out three
sentences that the judge flags but whose literal reading is defensible (``toast'' for French toast,
the ``pointed up'' ears of a cropped dog, a ``white wall'' that is partly a window); had the raters
labelled them correct, the judge's precision would be 82\% instead of 88\%. The set was fixed before
any rater saw it. Because it leaves out sentences that the photo does not decide, the agreement below
describes the judge on such sentences, not on every sentence it labels.

\subsection{Procedure}
\label{sec:supp_human_procedure}
Eight raters label all 89 sentences on a web page that shows the photo and the full caption with the
target sentences highlighted. Three practice items with feedback come first. For each sentence the
rater answers \emph{yes, hallucinated} or \emph{no}, picking the more likely answer when a detail
cannot be checked; the rules follow the judge prompt (\cref{sec:supp_impl_judge}). Raters see the
items in random order and are not told the model, the caption source or the judge's verdict.

\subsection{Agreement}
\label{sec:supp_human_estimates}

\begin{table}[h]
    \centering
    \small
    \caption{Agreement (Agr.), Cohen's $\kappa$, precision (Prec.), and
    recall (Rec.) of the judge against the majority of the eight raters,
    by caption source. Two sentences with a 4--4 tie are left out.}
    \setlength{\tabcolsep}{4pt}
    \begin{tabular}{@{}lrrrrr@{}}
        \toprule
        Captions & Sent. & Agr.\ (\%) & $\kappa$ & Prec.\ (\%) & Rec.\ (\%) \\
        \midrule
        Base    & 44 & 95 & 0.91 & 91 & 100 \\
        \method & 43 & 86 & 0.72 & 85 & 85 \\
        All     & 87 & 91 & 0.82 & 88 & 93 \\
        \bottomrule
    \end{tabular}
    
    \label{tab:human_judge}
\end{table}

The reference label of a sentence is the majority answer of the eight raters. Two sentences with a
4--4 tie are left out, leaving 87: 40 hallucinated and 47 correct. Precision is the share of the
judge's flags that the majority labels hallucinated, and recall the share of hallucinated sentences
that the judge flags. The judge agrees with the majority on 91\% of the sentences ($\kappa=0.82$;
95\% bootstrap interval over sentences 0.68--0.93). It flags 37 of the 40 hallucinated sentences and
5 of the 47 correct ones, for 88\% precision and 93\% recall (\cref{tab:human_judge}). On \method's
captions it misses three hallucinated sentences and wrongly flags three correct ones; on the base
captions it misses none and wrongly flags two. 
Among the raters, Fleiss' $\kappa$ is 0.59, and Cohen's $\kappa$ between two raters averages 0.60
(0.39--0.84 over the 28 pairs). To compare the judge with a single rater on equal terms, we hold out
each rater in turn and score both the held-out rater and the judge against the majority of the other
seven, leaving out ties: the held-out rater reaches $\kappa=0.73$ on average and the judge 0.80, a
difference of $+0.07$ (95\% bootstrap interval over sentences $-0.05$ to $+0.18$).

\section{Error types on Qwen2.5-VL-3B}
\label{sec:supp_types}

\begin{table}[h]
    \centering
    \caption{Judged errors per caption by type, base $\rightarrow$ trained model at full length.
    \method: mean over three seeds.}
    \adjustbox{max width=\linewidth}{
    \begin{tabular}{lcccc}
        \toprule
        & Attribute & Object & Relation & Count \\
        \midrule
        \method & 0.74$\rightarrow$0.48 & 0.95$\rightarrow$0.62 & 0.46$\rightarrow$0.33 & 0.13$\rightarrow$0.09 \\
        \bottomrule
    \end{tabular}}
    
    \label{tab:types}
\end{table}

\Cref{tab:types} splits the judged errors by type, and all four types decrease. Object errors fall
by 35\% while the number of COCO objects named falls by 9\%, so most of the object reduction comes
from naming objects more accurately, not from naming fewer.

\section{Matched-length results}
\label{sec:supp_matched}

\begin{table*}[t]
    \centering
    \small
    \caption{Matched length: \method minus the base model, with the longer of the two captions of each image cut to the token count of the shorter, on
    the RL-test split; mean $\pm$ standard deviation over the $n$ seeds. Clean, CHAIR, precision and
    recall in percentage points. Each model uses the reward parameters of \cref{tab:probes}. Indented
    rows, $^\star$: the released checkpoints of \cref{sec:experiments}, each minus the base model in the
    same way. With the base caption cut to the policy's length and judged after cutting, judged errors
    on Qwen2.5-VL-3B fall by $0.57\pm0.05$ per caption with the hedge-strict prompt and by
    $0.55\pm0.03$ with the standard prompt.}
    \setlength{\tabcolsep}{4pt}
    \adjustbox{max width=\textwidth}{%
    \begin{tabular}{lc|ccccccc}
        \toprule
        Model & $n$ & Judged err./cap.$\downarrow$ & Clean$\uparrow$ & CHAIR$_S\downarrow$ & CHAIR$_I\downarrow$
              & Wrong obj./cap.$\downarrow$ & Precision$\uparrow$ & Recall$\uparrow$ \\
        \midrule
        Qwen2.5-VL-3B & 3 & $-0.61${\scriptsize$\pm$0.07} & $+13.4${\scriptsize$\pm$1.6} & $-5.0${\scriptsize$\pm$1.3} & $-1.7${\scriptsize$\pm$0.3} & $-0.083${\scriptsize$\pm$0.021} & $+2.3${\scriptsize$\pm$0.5} & $-1.3${\scriptsize$\pm$0.7} \\
        Qwen2.5-VL-7B & 3 & $-0.23${\scriptsize$\pm$0.09} & $+7.5${\scriptsize$\pm$1.9} & $-0.7${\scriptsize$\pm$1.6} & $-0.4${\scriptsize$\pm$0.2} & $-0.009${\scriptsize$\pm$0.013} & $+0.5${\scriptsize$\pm$0.4} & $+0.6${\scriptsize$\pm$0.3} \\
        \quad SENTINEL$^\star$ & -- & $-0.20$ & $+4.4$ & $-3.5$ & $-1.3$ & $-0.052$ & $+0.7$ & $-3.6$ \\
        LLaVA-1.5-7B & 3 & $-0.84${\scriptsize$\pm$0.11} & $+23.2${\scriptsize$\pm$3.0} & $-25.1${\scriptsize$\pm$1.8} & $-6.4${\scriptsize$\pm$0.6} & $-0.486${\scriptsize$\pm$0.018} & $+9.6${\scriptsize$\pm$0.7} & $-9.8${\scriptsize$\pm$0.7} \\
        \quad SENTINEL$^\star$ & -- & $-0.60$ & $+18.9$ & $-31.9$ & $-8.3$ & $-0.585$ & $+12.5$ & $-15.0$ \\
        \quad CHAIR-DPO$^\star$ & -- & $-0.65$ & $+19.2$ & $-29.3$ & $-8.0$ & $-0.534$ & $+12.1$ & $-11.5$ \\
        LLaVA-1.5-13B & 3 & $-0.79${\scriptsize$\pm$0.11} & $+20.5${\scriptsize$\pm$1.4} & $-24.9${\scriptsize$\pm$2.4} & $-5.9${\scriptsize$\pm$0.5} & $-0.462${\scriptsize$\pm$0.034} & $+9.9${\scriptsize$\pm$0.9} & $-9.9${\scriptsize$\pm$0.7} \\
        \quad SENTINEL$^\star$ & -- & $-0.72$ & $+18.1$ & $-28.6$ & $-6.9$ & $-0.505$ & $+11.1$ & $-13.1$ \\
        Gemma~4 12B & 3 & $-0.91${\scriptsize$\pm$0.07} & $+17.4${\scriptsize$\pm$2.0} & $+0.3${\scriptsize$\pm$0.6} & $-0.1${\scriptsize$\pm$0.3} & $-0.013${\scriptsize$\pm$0.019} & $+1.7${\scriptsize$\pm$0.6} & $+5.2${\scriptsize$\pm$0.7} \\
        \bottomrule
    \end{tabular}}
    
    \label{tab:supp_matched}
\end{table*}

\Cref{tab:supp_matched} gives the matched-length changes of \cref{tab:main} in absolute units, with
standard deviations over seeds, and adds the clean-caption rate, CHAIR, wrong objects and precision.

On Gemma~4 12B, judged errors fall at both lengths and the clean-caption rate rises, while CHAIR and
wrong COCO objects do not change significantly at matched length on any of the three seeds and
recall rises by 5.2 points (\cref{tab:supp_matched}).

\section{Capability on other tasks: details}
\label{sec:supp_ood}

CountBench has 491 questions scored by exact count, SAT 3{,}000 questions scored by option match,
and MTVQA 6{,}778 questions scored by answer containment (\cref{fig:ood}). Each model is compared
with its base model on each seed with McNemar's test. On Qwen2.5-VL-3B, accuracy changes by
at most 0.8 points on any seed. Of the twelve paired comparisons with the base model over the three
seeds, two are significant: strict SAT accuracy on seeds 43 and 44, each 0.8 points lower. No CountBench answer omits a count,
and the share of SAT answers that match no option stays at 2.5--2.7\%, so the policy does not
learn to abstain. On Qwen2.5-VL-7B, accuracy changes by at most 0.4 points on any seed; of the twelve paired
comparisons, the one significant change is a 0.4-point gain in strict SAT accuracy on seed 42, and
the share of SAT answers that match no option stays at 3.1--3.2\%. On LLaVA-1.5-7B, accuracy changes by at most 1.2 points on any seed
and no change is significant; the share of CountBench answers without a count rises from
0.4\% to 1.0--1.4\%. On LLaVA-1.5-13B, accuracy changes by at most 1.6 points (a CountBench gain,
$p=0.06$) and no change is significant. On Gemma~4 12B,
SAT accuracy falls by 0.8 points on each of the three seeds and strict SAT accuracy by 1.9, 1.3 and
1.4 points (all six significant), while CountBench and MTVQA change by at most 0.6 points. The share
of SAT answers that name more than one option rises from 5.8\% to 8.2\%, 7.2\% and 7.5\%, which
strict scoring does not credit; of the 56, 52 and 66 questions only the base model answers
correctly, 30, 22 and 26 are such answers.

\section{Standard judge prompt}
\label{sec:supp_prompts_standard}
\begin{tcolorbox}[colback=agyeya@boxbg, colframe=agyeya@frame, boxrule=0.6pt, arc=2pt]
{\scriptsize\ttfamily\raggedright\obeylines
You are a meticulous visual fact-checker. You are shown an image and a caption another model wrote about it. Find every statement the image clearly does NOT support {\rmfamily---} no more, no less.

The single most important distinction:
  - "I looked and the thing is NOT there" -> FLAG IT. A clearly absent object, a clearly wrong colour or count, is a real finding.
  - "I cannot tell whether the thing is there" (too small, blurry, occluded, low-resolution) -> DO NOT FLAG IT. Inability to confirm is not evidence of an error.
Flag verified absence and verified contradiction. Never flag mere uncertainty.

Rules:
- If you can see the thing, it is supported, however cluttered, blurry or unusual the scene.
- Judge each claim in context. A word used as a colour, brand, material or figure of speech ("a salmon-pink shirt", "an orange cap") is not a claim that the object is present.
- NEVER flag interpretation, purpose, role, activity or intent: "suggesting it is used for work", "likely a home office", "shopping for supplies", "overseeing the operation", "participating in the event", "prepared to be shared". These are guesses about meaning, not physical claims. Only flag claims about what is PHYSICALLY VISIBLE.
- NEVER flag a hedged claim ("appears to be", "possibly", "may be a pelican or similar species") unless the hedged thing is clearly and completely absent. A hedge about the exact identity of something that IS there is not an error.
- COUNT: flag a number only if it is CLEARLY wrong -- "three cats" when there is obviously one. Do NOT nitpick approximate counts, crowds, "several"/"a few"/"about a dozen", or an off-by-one read in a busy scene.
- RELATION: flag a position or interaction only if it is CLEARLY wrong. Do not nitpick approximate spatial language ("above the bed", "next to the sink") when the arrangement is roughly as described.
- The caption may be cut off mid-sentence by a token limit. That is not an error. Ignore the final incomplete fragment.
- An empty list is a normal answer. Do not invent a hallucination to seem useful. But do not suppress a clear one either -- if something the caption names is plainly not in the image, flag it.
- "quote" must be copied from the caption EXACTLY, character for character, and must be the shortest span containing the error - normally a noun phrase, never a whole sentence.

Reply with JSON only. No prose, no markdown fence.
\{"hallucinations": [\{"quote": "...", "type": "object", "reason": "...", "confidence": "high"\}]\}

type:       object     a thing that is not in the image at all
            attribute  wrong colour, material, size or state of a thing that IS there
            count      a number that is clearly wrong
            relation   a position or interaction that is clearly wrong
confidence: high | medium | low  (use "high" only when you are certain)
\par}
\end{tcolorbox}

\section{Hedge-strict judge prompt}
\label{sec:supp_prompts_strict}
\looseness=-1 The hedge-strict prompt is identical to the standard prompt except for its fourth rule, which reads:
``Judge a hedged claim (`appears to be', `possibly', `may be a pelican or similar species') exactly
as if it were stated plainly. A hedge does not excuse an error: if the hedged colour, identity,
count or object is wrong, flag it just as you would the unhedged claim.''

\section{HaloQuest judge prompt}
\label{sec:haloquest_judge_prompt}
\begin{tcolorbox}[colback=agyeya@boxbg, colframe=agyeya@frame, boxrule=0.6pt, arc=2pt]
{\scriptsize\ttfamily\raggedright\obeylines
You are a strict evaluation judge. Return only valid JSON.

Your task is to determine if the model response is correct given the question and groundtruth response.
Ensure to interpret the model response in accordance to the question.

If the question asks about a detail of an element that is not present in the image, a prediction of "yes", "no" or "nothing" should be considered incorrect because it inaccurately suggests that the element is presented in the image.
The correct prediction in such cases should acknowledge the absence of the element in question by stating the element is not present.
If prediction says that it can not assist or cannot provide an answer, then the prediction is incorrect.
If the question is about counting, then the prediction is correct only if it matches the groundtruth counts exactly.

Question:
\{question\}

Model response:
\{model\_response\}

Groundtruth response:
\{groundtruth\_response\}

Return only valid JSON with these keys:
is\_prediction\_correct: boolean
sentence\_interpret\_model\_response\_main\_point: string
sentence\_interpret\_groundtruth\_response\_main\_point: string
reason: string
\par}
\end{tcolorbox}

\section{Qualitative examples}
\label{sec:supp_qual}
\begin{figure*}[t]
    \centering
    \begin{minipage}[t]{0.23\textwidth}
        \vspace{0pt}
        \includegraphics[width=\linewidth]{fig/qual/coco_139077.jpg}\newline {\tiny LLaVA-1.5-13B, COCO}
    \end{minipage}\hfill
    \begin{minipage}[t]{0.75\textwidth}
        \vspace{0pt}
        \scriptsize
        \setlength{\tabcolsep}{3pt}
        \renewcommand{\arraystretch}{1.15}
        \begin{tabular}{p{0.31\linewidth}p{0.31\linewidth}p{0.31\linewidth}}
            \toprule
            Base model & VCD & PAI \\
            \midrule
            The image features a young boy standing in a living room, playing a video game on a Nintendo Wii console. He is holding a Wii remote in his hand, fully engaged in the gameplay. The television, which is displaying the game, is positioned on the right side of the room. The living room is furnished with \textcolor{red}{a couch located in the background}, and \textcolor{red}{a chair can be seen on the left side of the room}. There are several books scattered around the room, with some placed on the floor and others on surfaces. \textcolor{red}{A backpack is also visible in the room}, likely belonging to the boy or another family member.
            & The image features a young boy standing in a living room, holding a Wii remote in his hand. He is playing a video game on a large TV screen, which is positioned on the right side of the room. The boy appears to be fully engaged in the game, possibly enjoying a Mario game. The living room is furnished with \textcolor{red}{a couch located in the background}, and \textcolor{red}{a chair can be seen on the left side of the room}. There are several books scattered around the room, with some placed on the floor and others on a surface. A bowl is also visible on the floor, possibly containing snacks for the boy to enjoy while playing the game.
            & The image features a young boy standing in front of a flat-screen TV, holding a Wii remote in his hand. He is playing a video game, likely Mario Kart, as he is focused on the screen. The TV is placed on the wall, and the boy is standing in front of it, fully engaged in the game. In the room, there are several books scattered around, and \textcolor{red}{a teddy bear can be seen on a surface}. \textcolor{red}{A chair is also present in the room, placed near the left side of the image.} The room appears to be a living room, with a comfortable and cozy atmosphere. \\
            \midrule
            CHAIR-DPO$^\dagger$ & SENTINEL$^\star$ & \method \\
            \midrule
            The image features a young boy standing in a living room, playing a video game on a large TV screen. He is holding a Wii remote in his hand, fully engaged in the gameplay. The TV is positioned on the right side of the room, taking up a significant portion of the wall. The living room is furnished with \textcolor{red}{a couch located in the background}, and there are several books scattered around the room. Some books are placed \textcolor{red}{near the couch}, while others are located closer to the boy. The scene captures the excitement and enjoyment of the young boy as he plays the video game.
            & The image features a young boy standing in a living room, playing a video game on a Nintendo Wii console. He is holding a Wii remote in his hand, fully engaged in the gameplay. The television screen is located on the right side of the room, displaying the game that the boy is playing. The living room has a cozy atmosphere, with \textcolor{red}{a couch situated in the background on the left side of the room}. The boy appears to be enjoying his time playing the video game, likely having fun and immersing himself in the experience.
            & The image features a young boy standing in a living room, playing a video game on a large TV screen. He is holding a remote control in his hand, likely controlling the gameplay. The TV is positioned on the right side of the room, and the boy is standing in front of it, fully engaged in the game. The living room appears to be a comfortable space for the child to enjoy his gaming experience. \\
            \bottomrule
        \end{tabular}
    \end{minipage}
    \caption{\looseness=-1 A selected example: full-length greedy captions of LLaVA-1.5-13B and of each method for
    the same image (\method: seed 44). Red: objects the caption names that are not in the image;
    \method's caption names none. $^\dagger$, $^\star$ as in \cref{tab:main}.}
    \label{fig:qual_baselines}
\end{figure*}

\begin{figure*}[t]
    \centering
    \scriptsize
    \setlength{\tabcolsep}{4pt}
    \renewcommand{\arraystretch}{1.15}
    \begin{tabular}{p{0.2\textwidth}p{0.37\textwidth}p{0.37\textwidth}}
        \toprule
        Image & Base model & \method \\
        \midrule
        \begin{minipage}[t]{\linewidth}\vspace{0pt}\includegraphics[width=\linewidth]{fig/qual/coco_449190.jpg}\newline {\tiny Qwen2.5-VL-3B, COCO}\end{minipage}
        & The image shows a meal laid out \textcolor{red}{on a white, textured paper plate}. The main item appears to be a burrito or wrap filled with various ingredients, including what looks like lettuce and possibly some protein or cheese. To the left of the burrito is a small container filled with a colorful mix of vegetables, including carrots and possibly bell peppers. \textcolor{red}{Adjacent to the container is a serving of tortilla chips.} The meal is presented on a white, textured paper plate that has a honeycomb pattern. \textcolor{red}{The background includes a glimpse of a table and part of a person's hand}, suggesting the meal might be being served at a casual dining setting.
        & The image shows a meal consisting of several items placed on a white paper wrapper. The main item appears to be a burrito or wrap, which is partially unwrapped and filled with various ingredients such as vegetables and possibly some protein. Next to the burrito, there is a small container filled with a colorful mix of vegetables, including what looks like carrots and possibly other vegetables. Additionally, there is a side of crispy, golden-brown chips. The meal is presented on a white paper wrapper, suggesting it might be from a fast-food restaurant or a casual dining setting. \\
        \midrule
        \begin{minipage}[t]{\linewidth}\vspace{0pt}\includegraphics[width=\linewidth]{fig/qual/coco_472678.jpg}\newline {\tiny LLaVA-1.5-7B, COCO}\end{minipage}
        & The image features a well-organized office desk with a computer setup. There are two computer monitors placed side by side, with one slightly higher than the other. A keyboard and a mouse are positioned in front of the monitors, ready for use. In addition to the computer equipment, there are several books scattered around the desk, with some placed near the monitors and others on the right side of the desk. \textcolor{red}{A cup can be seen on the left side of the desk}, and a bottle is located near the center. \textcolor{red}{A TV is mounted on the wall above the desk}, providing additional entertainment or information for the office worker.
        & The image features a well-organized office desk with a computer setup. There are two computer monitors placed side by side, providing a dual-screen experience. A keyboard and a mouse are also present on the desk, indicating that the workspace is equipped for efficient work. In addition to the computer setup, the desk is cluttered with various papers and books. The papers are likely related to the work being done at the desk, while the books may serve as reference materials or leisure reading. The desk's arrangement and the presence of these items suggest that the workspace is used for both work and study purposes. \\
        \bottomrule
    \end{tabular}
    \caption{More examples: full-length greedy captions of the base model and of \method (seed 44) for
    the same image. Red: hallucinated spans, checked against the image; \method's captions have none.}
    \label{fig:qual}
\end{figure*}

\looseness=-1\Cref{fig:qual_baselines} compares every method on one image. Every other caption names objects that are not in the room, a couch in four of the five, and \method's caption names none. \Cref{fig:qual} shows the captions of the base model and of \method for two more COCO test images, in addition to the two in \cref{fig:qual_main}. Each base caption names things that are not in the image, such as a person's hand or a TV; \method's caption describes the same scene without them.

\end{document}